\documentclass[10pt,twocolumn,letterpaper]{article}

\usepackage[pagenumbers]{cvpr}

\definecolor{cvprblue}{rgb}{0.21,0.49,0.74}
\usepackage[pagebackref,breaklinks,colorlinks,allcolors=cvprblue]{hyperref}

\usepackage{algorithm}
\usepackage{algpseudocode}
\usepackage{subcaption}
\usepackage{xcolor}
\usepackage[normalem]{ulem}

\usepackage{booktabs,multirow,graphicx,amssymb}
\usepackage{xcolor}
\usepackage{bbding}  %
\definecolor{tabgreen}{RGB}{0,140,0}
\definecolor{tabred}{RGB}{180,0,0}
\definecolor{taborange}{RGB}{210,110,0} %

\useunder{\uline}{\ul}{}

\def\confName{CVPR}
\def\confYear{2027}

\title{GAMES: Hierarchical Graph-Guided Agentic Modeling for Editable Scenes from Multi-View RGB Images}

\author{
Li Lv$^{1,2}$ \quad Shijie Wang$^{1}$ \quad Bofeng Wu$^{1}$ \quad Yu Chen$^{1}$\\
Haoxuan Zhao$^{1}$ \quad Jianfei Ge$^{1}$ \quad Jiangjian Xiao$^{1}$\\[3pt]
{\normalsize $^{1}$Ningbo Institute of Materials Technology and Engineering, Chinese Academy of Sciences}\\
{\normalsize $^{2}$Ningbo University}\\[3pt]
{\small\url{https://cnitech-cv-lab.github.io/GAMES/}}
}

\makeatletter
\def\theHALG@line{\arabic{algorithm}.\arabic{ALG@line}}
\apptocmd{\@maketitle}{%
  \par\noindent
  \begin{minipage}{\textwidth}
    \centering
    \captionsetup{hypcap=false}
    \includegraphics[width=\linewidth]{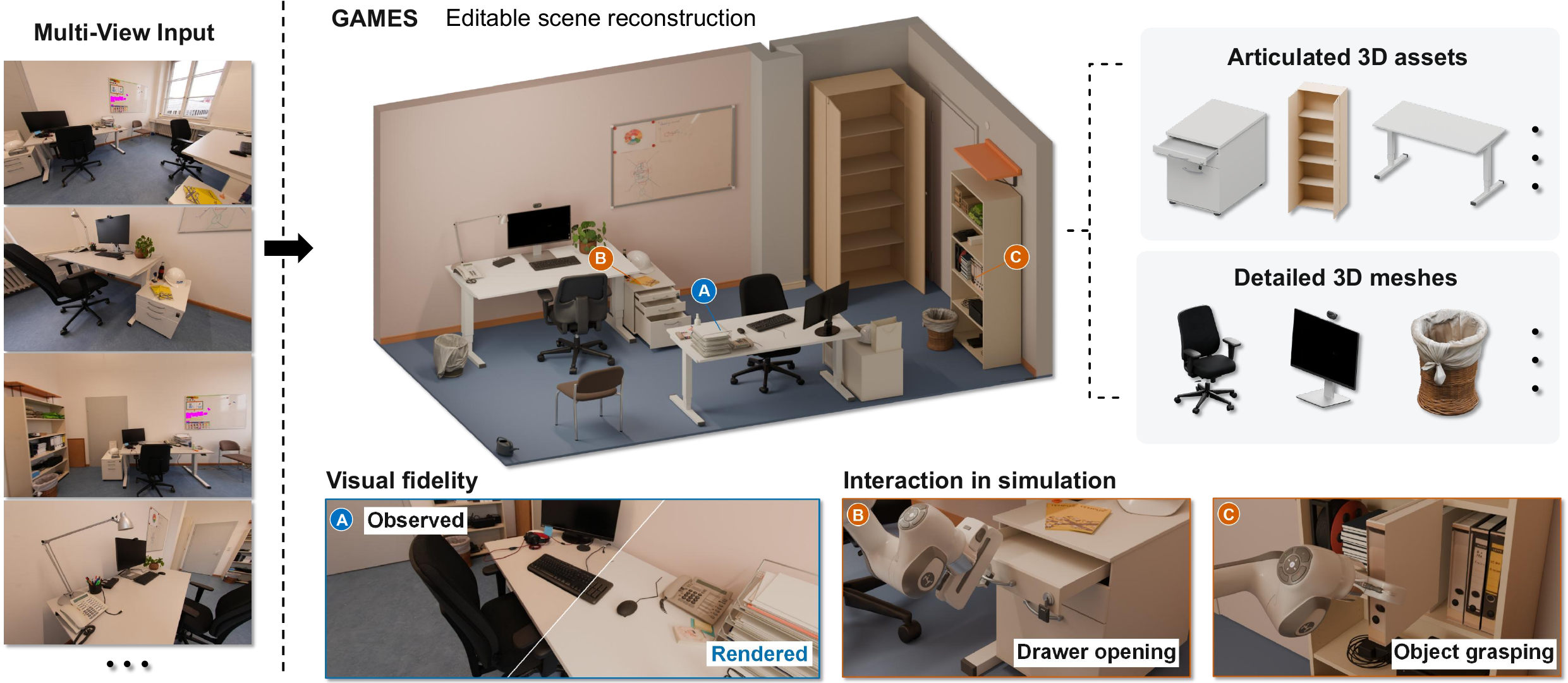}
\captionof{figure}{
    \textbf{GAMES reconstructs interactive, editable scenes from posed multi-view images.} Hybrid modeling combines articulated structures with detailed surface geometry in one scene. Inset A compares an observed view with its rendering. Insets B and C demonstrate drawer opening and object grasping in simulation, illustrating part-level and object-level interaction, respectively.
}
    \label{fig:teaser}
  \end{minipage}
  \par\vspace{1em}
}{}{%
  \PackageError{teaser}
    {Failed to patch title}
    {Check whether the CVPR template has been modified.}
}
\makeatother

\usepackage{xcolor}
\usepackage{colortbl}

\definecolor{bestcolor}{RGB}{137,215,243}
\definecolor{secondcolor}{RGB}{216,242,250}

\newcommand{\best}[1]{\cellcolor{bestcolor}\textbf{#1}}

\newcommand{\second}[1]{\cellcolor{secondcolor}#1}
\begin{document}
\maketitle
\begin{abstract}
Reconstructing interactive, editable scenes from multi-view RGB images requires accurate object geometry, appearance, and spatial relationships, together with individually manipulable objects. Existing methods often struggle to faithfully recover object shapes and layouts. We present GAMES, an agentic framework that turns spatial dependencies into an explicit reconstruction schedule. Specifically, GAMES combines predicted geometry with multi-view instance evidence to construct a hierarchical scene graph encoding support and attachment relations. We combine procedural modeling with image-to-3D generation to initialize the scene, accommodating both interactive structures and complex geometry. Guided by the hierarchy, the agent refines object geometry and layout against the original observations in parent-to-child order, with subsequent corrections informed by the updated scene context. Geometric corrections take the form of part-parameter edits for procedural assets and control-lattice deformations for generated meshes. The framework further recovers missed objects as independent assets, corrects contact gaps and interpenetration, and alternates material and lighting refinement. The resulting scenes closely match the observed geometry, layout, and appearance. On ScanNet++ and Replica, GAMES achieves lower Chamfer distance and higher F@5cm than all evaluated baselines, and leads on PSNR, SSIM, and LPIPS on held-out views.

\end{abstract}

\section{Introduction}
\label{sec:intro}
Reconstructing real-world environments as interactive and editable 3D scenes supports robotic simulation and interactive virtual environments~\cite{chen2024urdformer,xia2024video2game,NEURIPS2025_ee4bfd01}. Such scenes require accurate geometry, appearance, and spatial relationships, together with assets that capture complex surface geometry and support part-level interaction. Reconstruction from multi-view RGB images must meet these geometric and functional requirements while faithfully matching the observed scene.

Advances in image-to-3D generation provide detailed textured assets for compositional scene reconstruction~\cite{xiang2026native,lai2025hunyuan3d,li2026pixal3d}. Recent approaches generate individual objects from image observations and assemble them into coherent scenes~\cite{qin2026lucida,xia2026simrecon}. While these approaches recover detailed object geometry, they do not explicitly model the internal joints needed for part-level interaction. With rapid advances in large multimodal models, recent methods use visual reasoning and code generation to construct assets with explicit parts and joints~\cite{zhou2026articraft,le2025articulate}. These capabilities also support agentic reconstruction systems that use observation feedback and modeling tools to iteratively edit scene geometry and layout~\cite{huang2026literealityagent,xie2026codimrecon}. These advances support the construction and refinement of interactive scenes, but matching reconstructed assets to the observed instances remains challenging in two connected respects. At the object level, assets may differ from the observed instances in internal proportions and local surface geometry. Such discrepancies cannot be fully corrected through pose and scale adjustments alone. At the scene level, geometric corrections are coupled by spatial dependencies: changing a supporting object's geometry or placement alters the constraints on the objects it supports. Refinement must therefore correct instance-specific geometric errors while maintaining consistency between dependent objects.

To address these challenges, we present \textbf{GAMES}, an agentic framework for reconstructing editable scenes from posed multi-view observations. GAMES constructs a hierarchical scene graph that associates each object with its visual and geometric evidence and encodes support and attachment relations. The graph schedules refinement from parents to children, incorporating each correction into the shared scene before dependent objects are processed. We initialize editable assets through procedural modeling and image-to-3D generation to accommodate both part-level interaction and complex surface geometry. For each asset, the agent compares rendered views with the original observations to diagnose shape and placement discrepancies. It adjusts part dimensions, relative positions, and assembly parameters for procedural assets while preserving existing joint structures, and applies control-lattice deformation as well as pose and scale adjustment to generated meshes. Geometric checks and multi-view rendering feedback guide further edits. The agent also uses the graph to prioritize supporting furniture and revisits the associated input views to identify objects missed during initialization. It estimates their dimensions and placement and reconstructs them as independently editable assets. Finally, GAMES corrects surface contacts and refines materials and lighting to improve spatial consistency and appearance.

We evaluate GAMES on ScanNet++~\cite{yeshwanth2023scannet++} and Replica~\cite{straub2019replica}, demonstrating improved geometric reconstruction accuracy and rendering fidelity over state-of-the-art methods. Our contributions are threefold:
\begin{itemize}
    \item A scene reconstruction and refinement framework guided by a hierarchical scene graph, which links instance evidence with support and attachment dependencies as well as coordinates agentic edits within a shared, progressively updated scene.
    \item A hybrid asset reconstruction and refinement module that accommodates complex geometry and part-level interaction, with observation-guided correction through procedural parameter edits and agent-controlled mesh deformation.
    \item An object completion step that uses the scene graph to prioritize supporting furniture and revisits the associated views to reconstruct missed objects as independently editable
assets.
\end{itemize}

\section{Related Works}
\label{sec:formatting}

\begin{figure*}[htp]
\centering
\captionsetup{type=figure}
\includegraphics[width=1.0\textwidth]{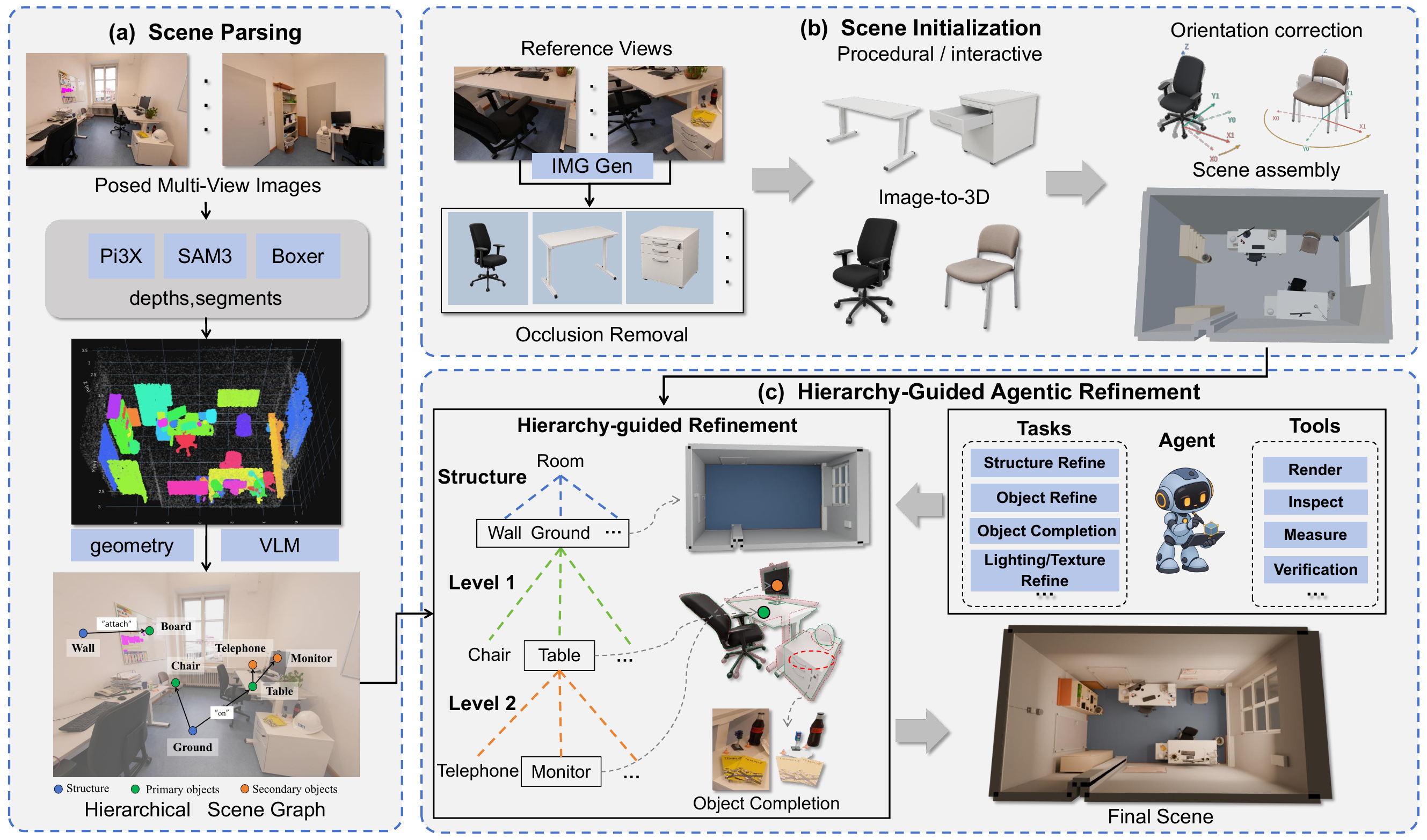}
\captionof{figure}{\textbf{Overview of GAMES.} (a) Scene parsing estimates geometry and associates multi-view observations to construct a hierarchical scene graph. (b) Hybrid scene initialization generates object references, reconstructs procedural or image-to-3D assets, and aligns them into an initial scene. (c) Hierarchy-guided agentic refinement progressively improves scene structure, object geometry, completeness, and appearance through tool-assisted editing and verification.}
\label{fig_2}
\end{figure*}

\paragraph{Editable Scene Reconstruction.}
Research on constructing editable 3D scenes includes text-driven
scene generation and observation-driven reconstruction. Text-driven methods~\cite{scenesmith2026,xia2026sage,xu2026museagentic3dscene,xu2026gif,ling2026scenethesis} generate environments from language descriptions or task specifications, improving controllability and physical plausibility. These methods primarily aim to generate plausible environments that satisfy the specified conditions, rather than faithfully reconstruct a particular observed scene. Observation-driven methods use visual and geometric data captured from real environments to reconstruct objects and their spatial arrangements. SimRecon~\cite{xia2026simrecon}, Video2Game~\cite{xia2024video2game}, and HoloScene~\cite{xia2026holoscene} reconstruct interactive worlds from video, while LiteReality~\cite{NEURIPS2025_ee4bfd01} combines asset retrieval and material recovery to construct editable scenes from RGB-D scans. Although these approaches produce interactive scene representations, discrepancies in object shape, proportions, and placement can persist. Our work focuses on improving the fidelity of reconstructed object geometry and spatial layout while preserving scene editability and interactivity.

\paragraph{3D Asset Generation and Articulated Modeling.}
Research on 3D asset generation addresses both the recovery of object geometry and appearance and the modeling of parts and joints for interaction. Image-to-3D approaches range from multi-view synthesis~\cite{liu2023zero,long2024wonder3d} to 3D reconstruction and generative models~\cite{lai2025hunyuan3d,xiang2026native,gu2026seed3d,chen2026sam}, enabling shape and surface appearance recovery from visual inputs. Articulated modeling additionally makes part connections and motion parameters explicit. URDFormer~\cite{chen2024urdformer} and Articulate-Anything~\cite{le2025articulate} combine input conditions with existing geometric assets to infer or generate articulation structures, while Articraft~\cite{zhou2026articraft} jointly constructs part geometry and joints through procedural modeling. In this work, we combine image-to-3D generation with procedural modeling and retain both asset types in editable form, allowing subsequent refinement to adjust complex surface geometry and internal part structure according to scene observations.

\paragraph{Agentic 3D Scene Reconstruction.}
Advances in the reasoning and tool-use capabilities of vision-language models have enabled agents to iteratively construct and refine 3D scenes by executing modeling operations and inspecting rendered results. SceneCraft~\cite{hu2024scenecraft} and BlenderAlchemy~\cite{huang2024blenderalchemy} explore programmatic scene construction and visually guided editing, while VIGA~\cite{yin2026viga} and Thinking in Blender~\cite{he2026thinking} reconstruct editable scene programs from visual inputs through program execution, rendering comparisons, and iterative revision. For real-world scene reconstruction, Lucida~\cite{qin2026lucida} aligns generated assets with observations through agent-controlled pose and scale adjustments. LiteReality-Agent~\cite{huang2026literealityagent} integrates measurement, editing, and verification tools into scene-program refinement, while CoDimRecon~\cite{xie2026codimrecon} extends reconstruction to deformable curves, surfaces, and volumes, using simulated behavioral feedback to revise geometry and physical models. Although these methods use observational feedback and tool-based verification for local corrections, discrepancies in object geometry and layout can persist. 
In this paper, we use a hierarchical scene graph to organize observation-guided agentic refinement of object geometry and placement, with part-parameter editing for procedural assets and control-lattice deformation for generated meshes. The resulting framework reconstructs editable scenes that closely match real-world observations.

\section{Method}
\label{sec:method}

In this section, we present GAMES (in Figure~\ref{fig_2}), a hierarchical scene graph-guided agentic framework for reconstructing interactive, editable 3D scenes from posed multi-view images. 

\subsection{Object-Centric Scene Graph Construction}
\label{sec:scene_graph}

We represent the observed scene as an object-centric graph $\mathcal{G}=(\mathcal{V},\mathcal{E})$ that unifies multi-view evidence and spatial dependencies. The nodes in $\mathcal{V}$ represent room structures and object instances. Each object node $v_i$ carries visual and geometric evidence $\mathcal{A}_i$, while directed edges in $\mathcal{E}$ specify support and attachment relations that define a parent-child hierarchy. This graph supports subsequent asset reconstruction and refinement.

\subsubsection{Object-Level Evidence Aggregation}
We use geometry predicted by Pi3X~\cite{wang2026pi3} to
localize 3D object candidates with Boxer~\cite{boxer2026}
and obtain per-view instance masks with SAM~3~\cite{carion2026sam3}. We project visible 3D points into the masks and aggregate votes across views within each semantically compatible 3D candidate to assign the points to object instances. For each instance, we rank views by point visibility and projected object coverage. Starting with the top-ranked view, we iteratively add views of comparable quality with complementary viewing directions. The selected observations, object geometry, and semantic information form the evidence for node $v_i$:

\begin{equation}
    \begin{aligned}
        \mathcal{A}_i &= (c_i, B_i, \mathcal{P}_i, \mathcal{O}_i),\\
        \mathcal{O}_i &= \{(I_v,D_v,K_v,T_v)\mid v\in\mathcal{J}_i\},
    \end{aligned}
    \label{eq:object_evidence}
\end{equation}
where $c_i$, $B_i$, and $\mathcal{P}_i$ denote the semantic category, 3D bounding box, and object point cloud, respectively. The set $\mathcal{J}_i$ indexes the selected views, and each observation comprises an RGB image $I_v$, its paired depth map $D_v$, camera intrinsics $K_v$, and camera pose $T_v$.

\subsubsection{Hierarchical Relation Inference}
We use SpatialLM~\cite{SpatialLM} to estimate the room layout from the predicted point cloud, recovering walls as well as door and window openings. Together with floor and ceiling surfaces derived from the layout, the walls form the structural roots of the scene graph. Object-structure and inter-object dependencies are inferred from the geometric and semantic evidence in $\mathcal{A}_i$. Support relations are determined by matching lower surface samples from each object point cloud $\mathcal{P}_i$ to contacting horizontal surfaces of potential supporting objects or room structures. For attachment, the semantic category $c_i$ determines whether an object is eligible for attachment, while proximity to candidate host surfaces provides the geometric evidence. These geometric assignments provide an initial set of relations for visual verification: a VLM examines the selected RGB views in $\mathcal{O}_i$ and corrects parent assignments or relation types that conflict with the observed spatial configuration. The resulting relations define directed parent-child edges, forming a hierarchical scene structure.

\begin{figure}[t]
    \centering
    \includegraphics[width=\linewidth]{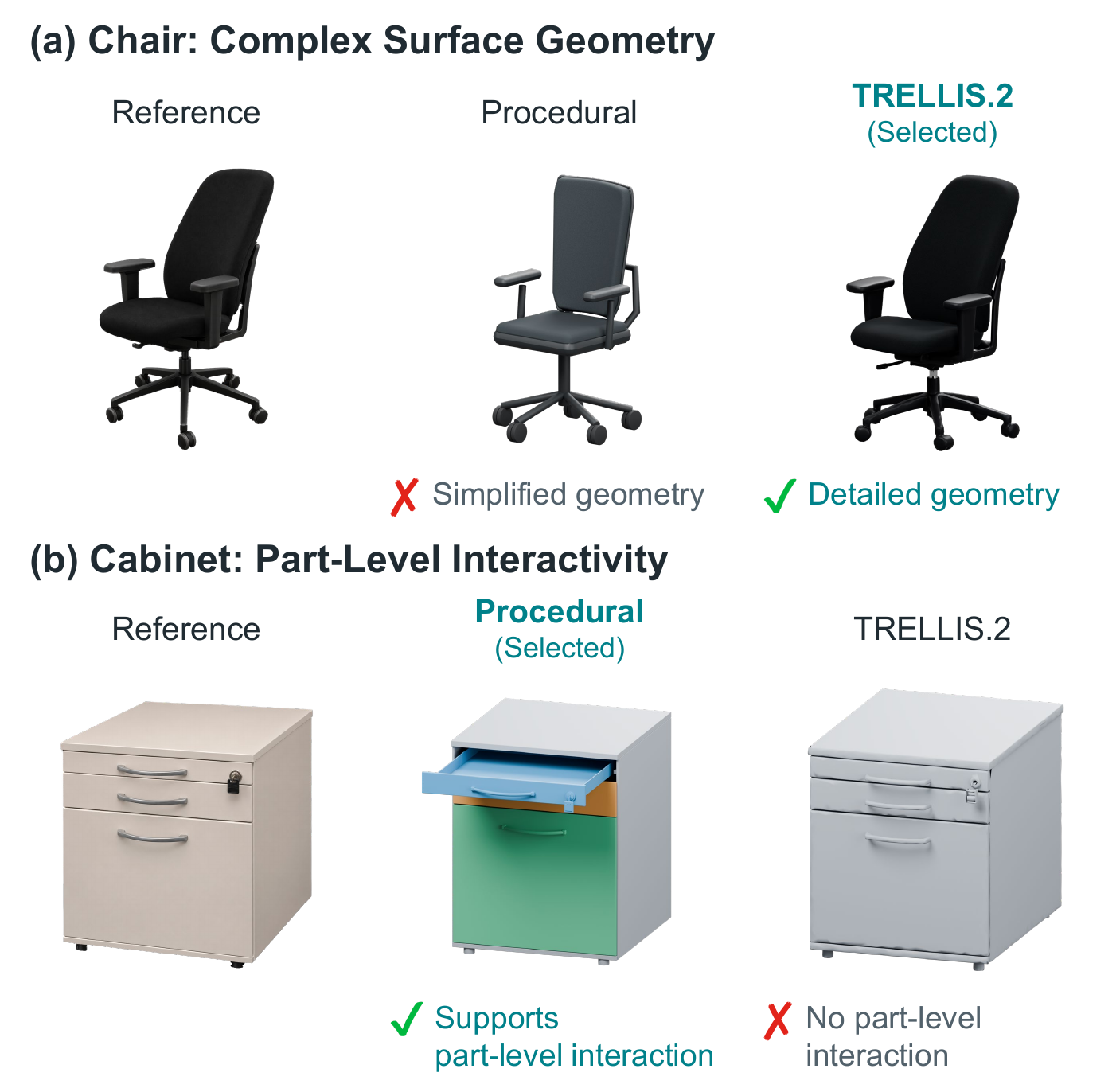}
    \caption{\textbf{Hybrid asset modeling.} Each row shows a synthesized object reference and the outputs of procedural modeling and TRELLIS.2. \textbf{(a)} For the chair, TRELLIS.2 is selected to capture complex surface geometry. \textbf{(b)} For the cabinet, procedural modeling is selected to enable part-level interaction through independently movable drawers.}
    \label{fig:geometric_editing}
\end{figure}

\begin{figure*}[t]
    \centering
    \includegraphics[width=\textwidth]{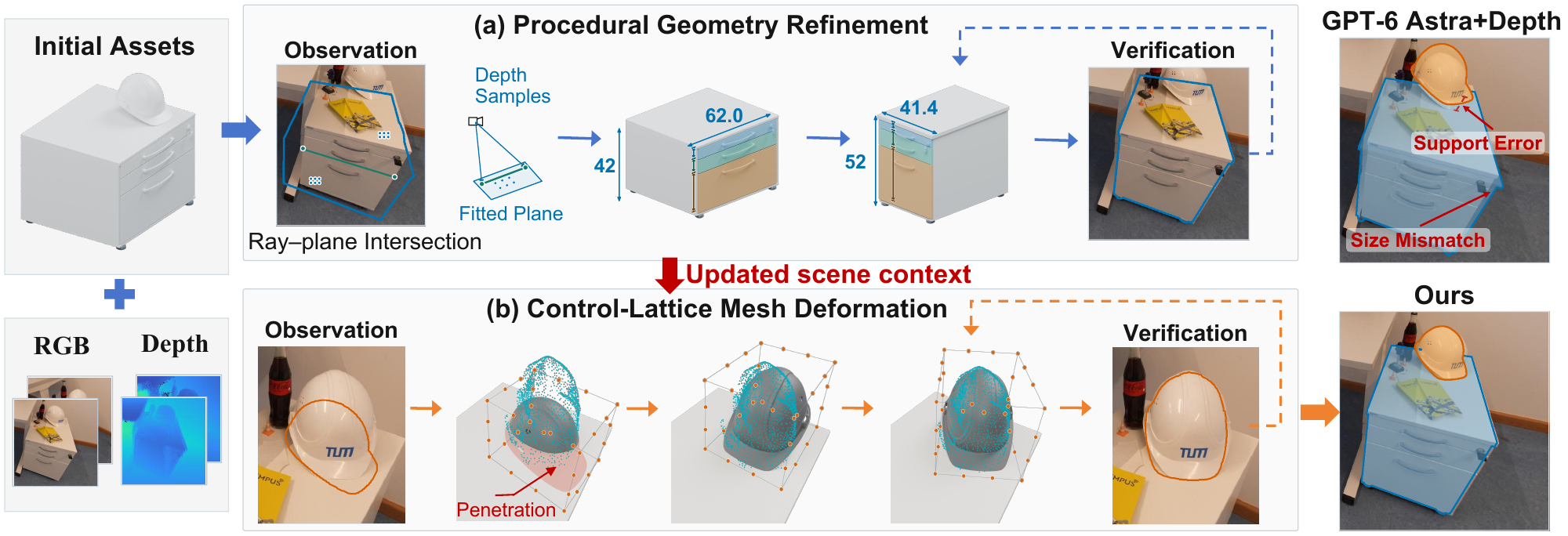}
\caption{
    \textbf{Observation-guided geometric refinement with
    parent-to-child scheduling.}
    (a) For the procedural cabinet, the agent fits planes to
    depth samples and uses ray--plane intersections to locate
    part boundaries.
    These measurements guide part and assembly parameter edits
    while preserving the existing joint structure.
    (b) For the generated helmet mesh, the agent iteratively
    adjusts control-lattice nodes, pose, and scale to align
    the mesh with observed points.
    Geometric checks and rendering feedback guide further edits.
    The cabinet update is incorporated into the shared scene
    before helmet refinement, providing updated spatial context
    for the supported object.
}
    \label{fig:geometric_refinement}
\end{figure*}

\subsection{Hybrid Scene Initialization}
\label{sec:hybrid_initialization}

Given the object evidence in $\mathcal{G}$, we reconstruct each object as an editable asset, choosing between procedural modeling and image-to-3D generation based on its structure. We then align the assets to the input observations and assemble the initial scene according to the spatial dependencies encoded in $\mathcal{G}$.

\subsubsection{Object Reference Synthesis}
To obtain a clearer reference for asset modeling, we condition an image generation model on the selected views $\mathcal{O}_i$, the object category $c_i$, and approximate dimensions derived from $B_i$. We prompt the model to depict the object in isolation, removing occluders and unrelated scene content while preserving its observed silhouette, proportions, number and arrangement of parts, and appearance. The resulting reference guides asset modeling, while the original observations remain the evidence for spatial alignment and subsequent refinement.

\subsubsection{Hybrid Asset Modeling}
A VLM selects a modeling route for each object based on its synthesized reference image and category, accounting for both surface geometry and part-level interaction. For objects with curved or irregular surfaces (e.g., the chair in Figure~\ref{fig:geometric_editing}(a)), TRELLIS.2~\cite{xiang2026native} generates a textured mesh from the reference image. For objects with regular structures or movable parts (e.g., the cabinet in Figure~\ref{fig:geometric_editing}(b)), a modeling agent generates and executes Blender~\cite{blender} code that specifies part geometry, materials, and joint parameters where applicable.

\subsubsection{Orientation Alignment and Scene Assembly}
We initialize the scale and position of each object asset by uniformly fitting it to its estimated box $B_i$ and aligning their bottom centers. To estimate object orientations, we use Orient Anything V2~\cite{wang2026orient} to predict relative rotations between asset renderings and the corresponding input images. We fuse these estimates across views to propose candidate orientations about the vertical axis of the scene. A coarse-to-fine search evaluates these proposals and alternative orientations using multi-view DINOv3~\cite{simeoni2025dinov3} patch-feature distances, subject to point-to-surface consistency checks. We assemble the aligned assets according to the support and attachment relations in $\mathcal{G}$ and apply placement adjustments in parent-to-child order to correct contact offsets. The assembled scene retains asset-to-node correspondence and preserves internal part and joint structures for subsequent refinement.

\subsection{Hierarchy-Guided Agentic Refinement}
\label{sec:agentic_refinement}

\subsubsection{Hierarchical Refinement Scheduling}
We organize scene refinement into object-specific refinement tasks ordered by the support and attachment dependencies in $\mathcal{G}$. Refinement begins with room structures and attached fixtures, then proceeds through the hierarchy from parents to children. Each correction is incorporated into the shared scene before the next task begins, so child refinement starts from a scene with updated parent configurations. Within this evolving spatial context, the agent modifies only the current geometry and placement of asset. 

\subsubsection{Observation-Guided Geometric Refinement}
For each target asset, the agent compares rendered views with the original observations in $\mathcal{O}_i$ to identify discrepancies in geometry and placement. It refines procedural assets through part and assembly parameter edits and generated meshes through control-lattice deformation and pose adjustment. Figure~\ref{fig:geometric_refinement} illustrates how these two operations are coordinated: the cabinet update is incorporated into the shared scene before the supported helmet is refined.

\paragraph{Procedural Geometry Refinement.}
We render the asset from the viewpoints in $\mathcal{A}_i$ and overlay the rendered silhouette and appearance on the corresponding input images to identify mismatches in object contours and part boundaries (Fig.~\ref{fig:geometric_refinement}(a)). It samples depth in the selected regions and fits surfaces where applicable. Comparing the fitted surfaces with their rendered counterparts reveals discrepancies in position and orientation. For planar parts, the agent locates visible boundaries by intersecting camera rays with the fitted planes, reducing reliance on depth measurements at object edges. The resulting boundary positions and separations reveal discrepancies in overall dimensions and part arrangement:
\begin{equation}
    \begin{aligned}
        \mathcal{D}_i^{\mathrm{asset}}
        &= \bigl(
            \Delta\mathbf{t}_i,\,
            \Delta\psi_i,\,
            \Delta\mathbf{s}_i
        \bigr),\\[2pt]
        \mathcal{D}_i^{\mathrm{part}}
        &= \bigl\{
            (\Delta\mathbf{s}_{ij},\,
             \Delta\mathbf{r}_{ij})
        \bigr\}_{j\in\mathcal{M}_i},
    \end{aligned}
    \label{eq:procedural_diagnosis}
\end{equation}
where $\Delta\mathbf{t}_i$, $\Delta\psi_i$, and $\Delta\mathbf{s}_i$ denote discrepancies in world-space position, orientation about the vertical axis, and overall dimensions, respectively. For each measured part $j\in\mathcal{M}_i$, $\Delta\mathbf{s}_{ij}$ and $\Delta\mathbf{r}_{ij}$ denote discrepancies in dimensions and asset-local position. Using these measurements, the agent adjusts the overall size and pose of the asset together with part dimensions and relative positions. It updates connected components and joint origins together while preserving joint types, axes, and motion ranges. Updated renderings and geometric checks guide the next round of measurements and edits.

\paragraph{Control-Lattice Mesh Deformation.}
For generated meshes, we use a regular 3D control lattice inspired by free-form deformation~\cite{sederberg1986free}. The agent compares renderings with the input views in $\mathcal{O}_i$ and geometric evidence in $\mathcal{P}_i$ to identify regions to correct and shape features to preserve (Fig.~\ref{fig:geometric_refinement}(b)). Using a preview of the indexed lattice, it selects nearby nodes and specifies their displacements according to differences in local position, extent, and contour. Trilinear interpolation transfers these displacements to the mesh vertices, and the updated pose and scale place the deformed mesh in the scene:
\begin{equation}
    \begin{aligned}
        F_i(\mathbf{x})
        &= \mathbf{x}
        + \sum_{k \in \mathcal{N}_i(\mathbf{x})}
        w_{ik}(\mathbf{x})\,\boldsymbol{\delta}_{ik}, \\[2pt]
        \mathbf{x}_i^{\mathrm{world}}
        &= \mathbf{L}_i F_i(\mathbf{x}) + \mathbf{t}_i,
    \end{aligned}
    \label{eq:agent_mesh_deformation}
\end{equation}
where $\mathbf{x}$ is the original vertex position in asset-local coordinates, $\mathcal{N}_i(\mathbf{x})$ indexes the eight enclosing lattice nodes, and $w_{ik}(\mathbf{x})$ is the trilinear weight of node $k$. The displacement $\boldsymbol{\delta}_{ik}$ is measured relative to the initial node position in the same coordinates, and $(\mathbf{L}_i,\mathbf{t}_i)$ maps the deformed vertex to world coordinates. After each edit, the agent checks for excessive local stretching, element inversion, and degenerate faces, then compares valid edits against the input views to assess residual misalignment and verify that key shape features are preserved. This feedback guides updates to the lattice displacements and the overall transform. The deformation preserves mesh connectivity, UV coordinates, and materials.

\subsubsection{Object Completion and Contact Correction}
To recover objects missed during instance extraction, we prioritize storage and supporting furniture in $\mathcal{G}$, select their preferred views from $\mathcal{O}_i$, and greedily add views to expand room coverage. The agent identifies missing objects by comparing scene renderings with the selected views and checks them against the scene inventory to avoid duplicates. For each missing object, it records image evidence and the support relation, estimates its dimensions and placement, and reconstructs and refines it as an independent procedural asset using rendering and geometric feedback.

We check mesh surfaces for gaps at support and attachment contacts and for interpenetration. Bounded translations correct these discrepancies while preserving asset geometry and articulation. Each parent translation also moves its dependent children, preserving their positions relative to the parent.

\subsubsection{Material and Lighting Refinement}
With geometry and spatial relations fixed, we initialize illumination and refine materials from room structures to their descendant objects in $\mathcal{G}$. The agent compares the original observations with scene renderings and diagnostic views of base color, roughness, and metallic inputs to adjust textures and reflectance. It evaluates each material update under fixed lighting. After this pass, the agent holds the materials fixed while adjusting global lighting, then uses multi-view rendering feedback to reassess the materials and correct remaining appearance discrepancies.
\section{Experiments}
\label{sec:experiments}

\begin{table*}[!t]
    \centering
    \caption{
    \textbf{Quantitative comparison on Replica and ScanNet++.}
    We compare GAMES with Fire3D, GenRecon, and GPT-6 Astra
    baselines using RGB-only or RGB-depth inputs.
    Geometry is evaluated using CD (cm), F-score at 5\,cm, and NC,
    while rendering fidelity is evaluated on held-out views.
    Dark and light blue indicate the best and second-best results
    for each metric within each dataset.
}
    \label{tab:comparison}

    \small
    \renewcommand{\arraystretch}{0.95}
    \setlength{\tabcolsep}{3pt}

    \begin{tabular*}{\textwidth}{
        @{\extracolsep{\fill}}llcccccc@{}
    }
        \toprule
        \multirow{2}{*}{Dataset}
        & \multirow{2}{*}{Method}
        & \multicolumn{3}{c}{Geometry}
        & \multicolumn{3}{c}{Rendering} \\

        \cmidrule(lr){3-5}
        \cmidrule(lr){6-8}

        &
        & CD(cm) $\downarrow$
        & F@5cm $\uparrow$
        & NC $\uparrow$
        & PSNR $\uparrow$
        & SSIM $\uparrow$
        & LPIPS $\downarrow$ \\

        \midrule

        \multirow{5}{*}{Replica}
        & GPT-6 Astra
        & 9.62 & 54.56 & 77.37
        & 13.0796 & 0.5762 & 0.5705 \\

        & GPT-6 Astra+depth
        & \second{4.63}
        & \second{70.04}
        & 85.73
        & \second{15.6379}
        & 0.6272
        & 0.4346 \\

        & Fire3D
        & 8.54 & 46.91 & 82.94
        & 13.8630 & 0.5925 & 0.5245 \\

        & GenRecon
        & 7.19
        & 57.74
        & \best{89.63}
        & 14.2908
        & \second{0.6355}
        & \second{0.4180} \\

        & Ours
        & \best{3.70}
        & \best{79.94}
        & \second{87.57}
        & \best{16.3469}
        & \best{0.6886}
        & \best{0.3928} \\

        \midrule

        \multirow{5}{*}{ScanNet++}
        & GPT-6 Astra
        & 10.88 & 41.41 & 73.19
        & 12.3133 & 0.6242 & 0.5632 \\

        & GPT-6 Astra+depth
        & 8.80
        & 48.45
        & 76.65
        & \second{13.5640}
        & 0.6529
        & 0.4904 \\

        & Fire3D
        & \second{7.32}
        & \second{52.45}
        & 79.37
        & 12.9381
        & 0.5997
        & 0.5261 \\

        & GenRecon
        & 8.66
        & 46.47
        & \best{84.84}
        & 12.0362
        & \second{0.7063}
        & \second{0.4635} \\

        & Ours
        & \best{5.14}
        & \best{70.76}
        & \second{82.56}
        & \best{16.7206}
        & \best{0.7759}
        & \best{0.3495} \\

        \bottomrule
    \end{tabular*}
\end{table*}
\begin{figure*}[!t]
    \centering

    \includegraphics[width=\textwidth]
        {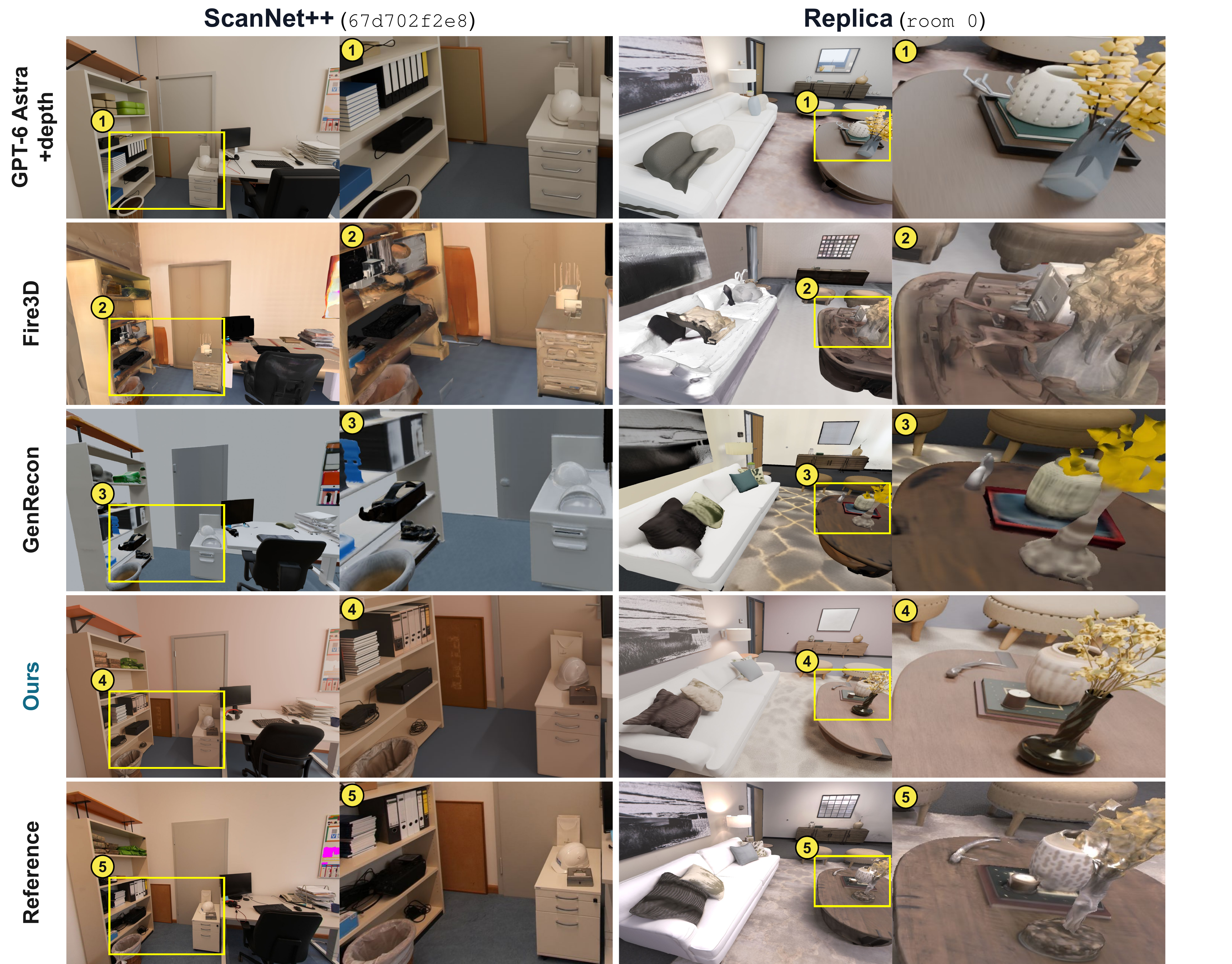}

\caption{
    \textbf{Qualitative comparison on ScanNet++ and Replica.}
    We compare GAMES with Fire3D, GenRecon, and the stronger
    RGB-depth variant of GPT-6 Astra.
    For each scene, the full view is paired with an enlarged
    crop of the region marked in yellow.
    Reference images are shown in the bottom row.
}
    \label{fig:qualitative_comparison}
\end{figure*}

\subsection{Experimental Setup}
\label{sec:experimental_setup}

\paragraph{Datasets.}
We conduct experiments on 15 scenes from ScanNet++~\cite{yeshwanth2023scannet++} and 5 scenes from Replica~\cite{straub2019replica}. For each scene, all methods use the same reconstruction images and held-out evaluation views, with dataset-provided camera intrinsics and poses establishing a common metric reference for evaluation.

\paragraph{Baselines.}
We compare GAMES with Fire3D~\cite{xia2026fire3d}, GenRecon~\cite{schmid2026genrecon}, and two configurations of GPT-6 Astra~\cite{openai_gpt6astra_2026}. For Fire3D and GenRecon, we use their released ScanNet++ pipelines and adapt them for Replica. GPT-6 Astra receives the input posed RGB images and GPT-6 Astra+depth receives the same RGB images and the same depth maps estimated by Pi3X~\cite{wang2026pi3} that GAMES uses. Both GPT-6 Astra configurations use the \texttt{Xhigh} reasoning setting and autonomously reconstruct scenes through Blender scripting and iterative rendering feedback.

\paragraph{Metrics.}
For reconstruction quality, we evaluate Chamfer distance (CD, cm), normal consistency (NC), and F-score at a 5\,cm threshold (F@5cm), using points uniformly sampled from the predicted and ground-truth mesh surfaces. For rendering fidelity, we evaluate PSNR~\cite{huynhthu2008psnr}, SSIM~\cite{wang2004image}, and LPIPS~\cite{zhang2018unreasonable} on held-out views.

\paragraph{Implementation Details.}
In this paper, we condition Pi3X on dataset-provided camera parameters for geometry prediction and use Boxer and SAM~3 for object localization and instance segmentation.
GPT-6 Astra, accessed through Codex with high reasoning effort, serves as both the VLM and the agent.
For asset initialization, GPT-Image-2~\cite{openai2026gptimage2} generates object reference images that guide procedural modeling or mesh generation with TRELLIS.2~\cite{xiang2026native}.
During refinement, procedural assets undergo up to two correction iterations, while generated meshes undergo up to three refinement iterations using a fixed $4\times4\times4$ control lattice.
Local model inference and rendering are performed on an NVIDIA GeForce RTX 4090 GPU, while GPT-6 Astra and GPT-Image-2 are accessed remotely. For further details, please refer to our supplementary material.

\subsection{Results}
\label{sec:results}

\paragraph{Quantitative Results.} 
GAMES improves geometric reconstruction and held-out-view rendering on both Replica and ScanNet++ (Table~\ref{tab:comparison}). Compared with the strongest baseline for each metric, GAMES reduces Chamfer distance by 0.93\,cm on Replica and 2.18\,cm on ScanNet++, while improving F@5cm by 9.90 and 18.31 percentage points, respectively. These gains indicate closer agreement with the reference surfaces at the 5\,cm threshold as well as a lower overall surface distance. The strongest baseline on CD and F@5cm shifts from GPT-Astra+depth on Replica to Fire3D on ScanNet++, a change that may partly reflect the different observation conditions of rendered Replica views and real camera captures in ScanNet++. GAMES also achieves the highest PSNR and SSIM and the lowest LPIPS on held-out views across both datasets, improving PSNR by 3.16\,dB over the best baseline on ScanNet++. It ranks second in normal consistency on both datasets, behind GenRecon.

\paragraph{Qualitative Analysis.}
As shown in Figure~\ref{fig:qualitative_comparison}, the baselines recover the main scene layout, but exhibit discrepancies in object geometry, relative placement, and rendered appearance. GAMES recovers instance-specific geometry and appearance while maintaining the observed spatial relationships. In the ScanNet++ example, GAMES reconstructs objects within the shelving unit that more closely match the reference in shape, proportions, and arrangement, while preserving clear drawer boundaries and handles on the adjacent cabinet. In the Replica example, it reconstructs distinct tabletop objects with more faithful overall shapes and relative positions. Beyond these geometric improvements, GAMES produces renderings that more closely resemble the reference images in overall appearance.

\begin{table}[t]
    \centering
\caption{
    \textbf{Ablation Results.}
    All variants share the same initialization.
    Results are averaged over five ScanNet++ scenes.
    Dark and light blue indicate the best and second-best results,
respectively.
}
    \label{tab:ablation}

    \small
    \renewcommand{\arraystretch}{1.08}
    \setlength{\tabcolsep}{3pt}

    \begin{tabular*}{\columnwidth}{
        @{\extracolsep{\fill}}cccccc@{}
    }
        \toprule
        \multicolumn{3}{c}{Components}
        & \multicolumn{3}{c}{Geometry} \\
        \cmidrule(lr){1-3}
        \cmidrule(lr){4-6}

        GR & HG & OC
        & CD(cm) $\downarrow$
        & F@5cm $\uparrow$
        & NC $\uparrow$ \\
        \midrule

        -- & -- & --
        & 14.7107
        & 40.3815
        & 69.1273 \\

        $\checkmark$ & -- & --
        & 5.2207
        & 67.0757
        & 81.1945 \\

        $\checkmark$ & $\checkmark$ & --
        & \second{4.7633}
        & \second{73.2863}
        & \second{81.6991} \\

        $\checkmark$ & $\checkmark$ & $\checkmark$
        & \best{4.6417}
        & \best{73.8383}
        & \best{81.8563} \\

        \bottomrule
    \end{tabular*}
\end{table}

 \begin{figure}[!t]
     \centering
     \includegraphics[width=\columnwidth]{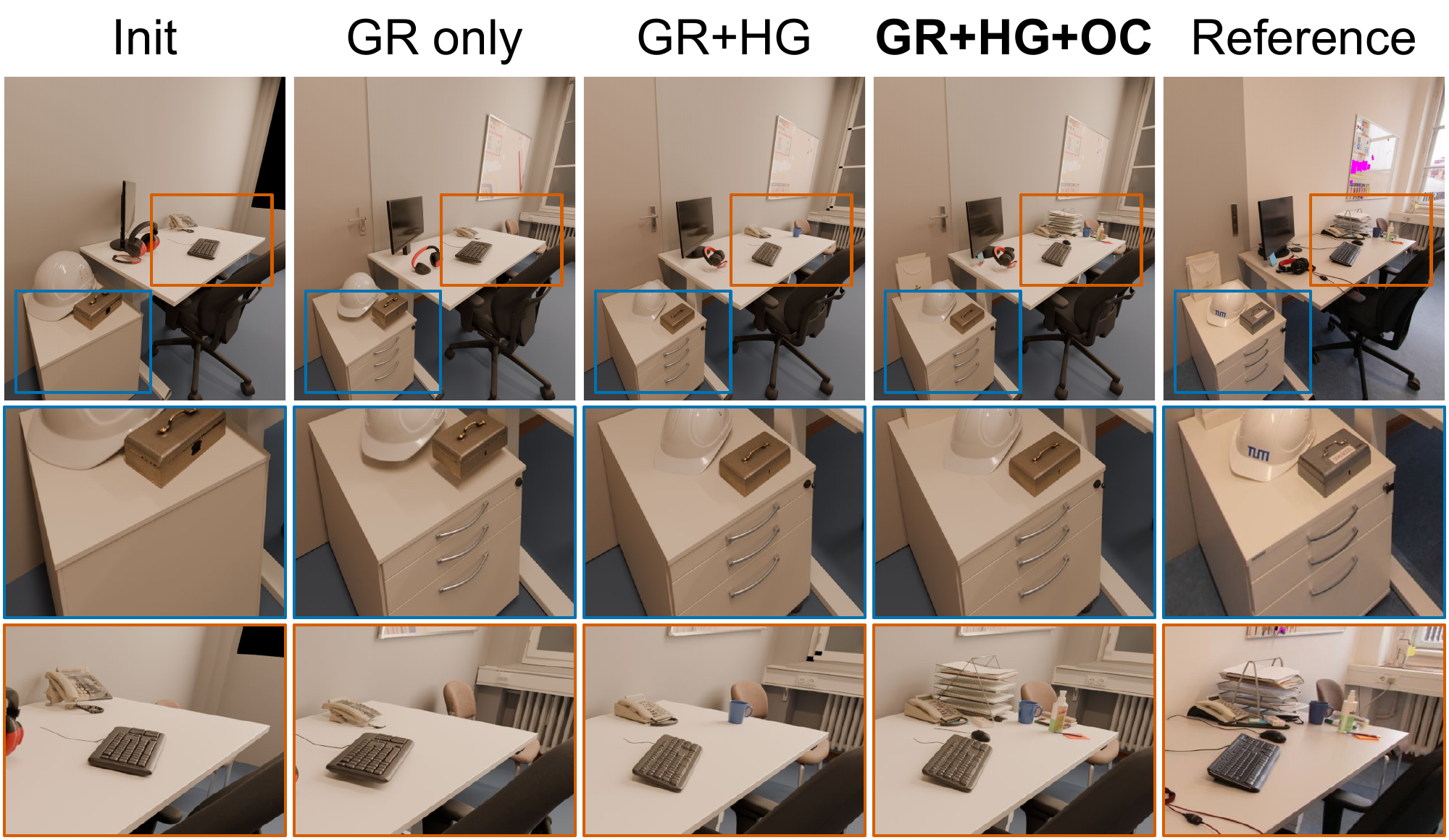}
\caption{
    \textbf{Qualitative ablation.}
    From left to right: initialization, GR only, GR + HG,
    GR + HG + OC, and the reference view.
    The middle row enlarges the \textbf{blue-boxed region},
    showing the progressive refinement of the cabinet
    geometry and the spatial arrangement of its supported
    objects.
    The bottom row enlarges the \textbf{orange-boxed region},
    where OC recovers missing tabletop objects,
    including document trays and a bottle.
}
    \label{fig:ablation}
\end{figure}

\subsection{Ablation Studies}
\label{sec:ablation_studies}

We evaluate the contributions of observation-guided geometric
refinement (GR), hierarchical guidance (HG), and object completion
(OC) on five ScanNet++ scenes and report the mean results. We
compare four variants that share the initialization described in
Section~\ref{sec:hybrid_initialization}: Init, GR only, GR + HG,
and GR + HG + OC. GR refines assets through procedural geometry
refinement or control-lattice mesh deformation. GR only follows a fixed,
non-hierarchical order, updating the shared scene after each refinement.
GR + HG uses the same refinement tools, iteration budgets, and
scene updates, but schedules edits according to the support and
attachment relations encoded in $\mathcal{G}$, refining parents
before their dependent children. OC
recovers omitted objects. All variants use identical lighting and
omit contact correction as well as material and lighting refinement.

As shown in Table~\ref{tab:ablation}, GR reduces CD by 9.49 cm and raises F@5cm
by 26.69 percentage points relative to initialization. Adding HG
further reduces CD by 0.46 cm and raises F@5cm by 6.21 percentage
points, demonstrating the benefit of dependency-aware scheduling.
Adding OC reduces CD by another 0.12 cm and raises F@5cm by
0.55 percentage points. In Figure~\ref{fig:ablation}, the blue box highlights
improvements in the cabinet's drawer structure and the placement
of objects it supports. The orange box shows missing tabletop
objects recovered by OC.

\section{Conclusion}

A key limitation of existing scene reconstruction methods is that support and attachment dependencies often remain implicit during refinement. As a result, changes to the geometry or pose of a parent object can leave dependent objects misaligned. To address this limitation, we introduce GAMES, an agentic framework for reconstructing editable scenes from multi-view RGB images. GAMES encodes these dependencies in a hierarchical scene graph and schedules refinement from parents to children. Each parent update is incorporated into the shared scene before its dependent objects are refined. The graph also guides the recovery of missed objects as independent assets. Experiments on Replica and ScanNet++ show that GAMES improves geometric reconstruction accuracy and rendering fidelity on held-out views compared with the evaluated baselines.

\section{LLM Usage Statement}

In this work, we used LLMs to assist with developing and debugging the experimental code and to polish the manuscript’s language. LLM-based agents also support asset generation and scene refinement within GAMES, as described in Sections~\ref{sec:method} and~\ref{sec:experimental_setup}. The authors reviewed and approved the final manuscript and take full responsibility for the reported methods, experiments, and conclusions.

{
    \small
    \bibliographystyle{ieeenat_fullname}
    \bibliography{main}
}

\clearpage
\maketitlesupplementary

\section{Experimental Protocol}
\label{sup:protocol}

\subsection{Scene Selection and View Splits}
\label{sup:scene_splits}

We evaluate GAMES on 15 ScanNet++ scenes and five Replica scenes. To assess both object geometry and relative placement, we prioritize single-room scenes with diverse objects, complex layouts, and multiple support or attachment relations. Table~\ref{tab:dataset} lists the scene IDs and the numbers of input and held-out views, and identifies the five ScanNet++ scenes used in the ablation study.

For ScanNet++, we follow the official DSLR train/test splits. We order the training frames by acquisition time. When a scene has $N>180$ training frames, we subsample at intervals determined by $N/180$ and, if needed, add previously unselected frames to obtain 180 distinct input views. For scene \texttt{67d702f2e8}, we use all 161 available training frames. We evaluate rendering quality on the official test frames.

For Replica, we uniformly sample 180 input views along each camera trajectory, then uniformly select 20 held-out views from the remaining frames in trajectory order.

\begin{table}[t]
    \centering
    \caption{\textbf{Evaluation splits for ScanNet++ and Replica.} A dagger (\(\dagger\)) marks scenes included in Table~\ref{fig_2} of the main paper.}
    \label{tab:dataset}
    \small
    \begin{tabular*}{\columnwidth}{@{\extracolsep{\fill}}llcc@{}}
        \toprule
        \textbf{Dataset} & \textbf{Scene ID} & \textbf{Input images} & \textbf{Test images} \\
        \midrule
        ScanNet++ & 1a3100752b              & 180 & 15 \\
                  & 1ada7a0617              & 180 & 17 \\
                  & 1c7a683c92\(^{\dagger}\) & 180 & 19 \\
                  & 303745abc7\(^{\dagger}\) & 180 & 18 \\
                  & 39f36da05b              & 180 & 24 \\
                  & 56a0ec536c\(^{\dagger}\) & 180 & 16 \\
                  & 67d702f2e8              & 161 & 25 \\
                  & 8b5caf3398\(^{\dagger}\) & 180 & 17 \\
                  & 9071e139d9              & 180 & 16 \\
                  & acd69a1746              & 180 & 16 \\
                  & b20a261fdf              & 180 & 14 \\
                  & f34d532901\(^{\dagger}\) & 180 & 18 \\
                  & f6659a3107              & 180 & 16 \\
                  & f8f12e4e6b              & 180 & 19 \\
                  & fb05e13ad1              & 180 & 20 \\
        \midrule
        Replica   & room\_0                 & 180 & 20 \\
                  & room\_1                 & 180 & 20 \\
                  & room\_2                 & 180 & 20 \\
                  & office\_3               & 180 & 20 \\
                  & office\_4               & 180 & 20 \\
        \bottomrule
    \end{tabular*}
\end{table}

\subsection{Baseline Implementation Details}
\label{sup:baseline_details}

\paragraph{Fire3D.} We use Fire3D v0.1.0 from the official GitHub repository\footnote{\url{https://github.com/xiahongchi/Fire3D}} at commit \nolinkurl{2368dd2f3909120cf90bbf8a17807abe9c41e600}. We obtain the model weights from the \texttt{hongchi/Fire3D} repository on Hugging Face at revision \nolinkurl{84d4246ba2a0f47c8b93fd9dd65a67d354afd668}.

\paragraph{GenRecon.} We use the GenRecon GitHub repository\footnote{\url{https://github.com/kasothaphie/GenRecon}} at commit \nolinkurl{eaf1468118d20469d17079a4a19737297d2ef87b}. The sparse structure, shape, and texture modules use the \nolinkurl{sparse_structure.pt}, \nolinkurl{shape_slat.pt}, and \nolinkurl{texture_slat.pt} checkpoints, respectively. The README at this commit provides download links hosted by the Technical University of Munich for all three checkpoints.

\paragraph{GPT-6 Astra.} We run both variants in Codex v0.164.0-alpha.11.1 with the reasoning level set to \texttt{xhigh}. Both receive the full RGB image sequence and corresponding camera poses, and use up to three refinement iterations per object and five rounds of material and lighting refinement per scene. The agent uses the input images to identify the room layout and recognizable object instances, then builds the scene in Blender and assigns materials to the objects. It compares renderings from the input viewpoints with the corresponding RGB images to identify missing objects and discrepancies in shape, proportions, placement, and appearance. The agent uses these findings to revise the scene and repeats the comparison after each revision.

The \textbf{GPT-6 Astra+depth} variant also receives the same Pi3X depth maps used by GAMES (Section~\ref{sec:experimental_setup} of the main paper). The agent pairs each depth map with its corresponding RGB frame, inspects depth values, identifies invalid regions, and generates paired RGB and depth previews. During modeling, it uses valid depth values to assess depth ordering, surface spacing, and occlusion boundaries. During refinement, it compares the rendered depth with the corresponding Pi3X depth at each input viewpoint to guide adjustments to object geometry and placement. Both variants save the final scene as an editable Blender file.

\paragraph{Related agentic methods.} LiteReality-Agent uses depth maps captured with an iPhone LiDAR sensor and relies on RoomPlan to estimate room layouts, object positions, and object orientations. GAMES estimates room layout and object geometry from posed multi-view RGB images. These input differences make a direct comparison under matched conditions difficult. The official implementation of CoDimRecon remained unavailable as of November~20, 2026, so we could not reproduce its results under our evaluation protocol.

\subsection{Metric Computation}
\label{sup:metrics}

\subsubsection{Geometry}
We evaluate geometry in metric scene coordinates. For each scene, we sample 500,000 points over the full surface of each mesh, yielding point sets $P$ for the predicted mesh and $Q$ for the ground-truth mesh. To draw each point, we select a triangle with probability proportional to its area, sample uniformly within that triangle, and assign the point the geometric unit normal of the triangle. For point sets $X$ and $Y$, let $y^*(x)$ denote the nearest neighbor in $Y$ of a point $x\in X$.

\paragraph{Chamfer distance.}
We compute the mean nearest-neighbor distance in each direction and average the two values. With distances measured in meters, the factor of 100 converts the result to centimeters:
\begin{align*}
    d(X,Y) &= \frac{1}{|X|}\sum_{x\in X}\|x-y^*(x)\|_2,\\
    \mathrm{CD}_{\mathrm{cm}} &= \frac{100}{2}\bigl[d(P,Q)+d(Q,P)\bigr].
\end{align*}

\paragraph{F-score at 5\,cm.}
Precision is the fraction of points in $P$ whose nearest neighbor in $Q$ is strictly less than $0.05\,\mathrm{m}$ away. Recall is the corresponding fraction from $Q$ to $P$. We report their harmonic mean as a percentage:
\[
    \mathrm{F@5cm}_{\%}
    = 100\,\frac{2\,\mathrm{Prec}\,\mathrm{Rec}}{\mathrm{Prec}+\mathrm{Rec}}.
\]

\paragraph{Normal consistency.}
We compute the absolute dot product between the unit normals of each nearest-neighbor pair. All pairs contribute, including those separated by more than 5\,cm. With $n_x$ denoting the unit normal at $x$, we compute
\begin{align*}
    c(X,Y) &= \frac{1}{|X|}\sum_{x\in X}\left|n_x^\top n_{y^*(x)}\right|,\\
    \mathrm{NC}_{\%} &= \frac{100}{2}\bigl[c(P,Q)+c(Q,P)\bigr].
\end{align*}

\subsubsection{Rendering}
For each held-out view, we render the scene using the corresponding camera intrinsics and pose. We compute PSNR, SSIM, and LPIPS by comparing the full rendering with the ground-truth RGB image. For each dataset, we report the arithmetic mean of each metric over all test images. Higher PSNR and SSIM and lower LPIPS indicate closer agreement.

\paragraph{PSNR.}
We normalize RGB values to $[0,1]$ and compute the mean squared error over all $N$ pixels and three color channels. Let $\hat I_i$ and $I_i$ denote the rendered and ground-truth RGB values at pixel $i$. We report PSNR in decibels:
\begin{align*}
    \mathrm{MSE} &= \frac{1}{3N}\sum_{i=1}^{N}\|\hat I_i-I_i\|_2^2,\\
    \mathrm{PSNR} &= -10\log_{10}(\mathrm{MSE}).
\end{align*}

\paragraph{SSIM.}
We compute local means, variances, and covariance separately for each RGB channel using an $11\times11$ Gaussian window with $\sigma=1.5$. For corresponding windows $x$ and $y$, the local score is
\[
    \mathrm{SSIM}(x,y)=
    \frac{(2\mu_x\mu_y+C_1)(2\sigma_{xy}+C_2)}
         {(\mu_x^2+\mu_y^2+C_1)(\sigma_x^2+\sigma_y^2+C_2)}.
\]
where $C_1=0.01^2$ and $C_2=0.03^2$. We apply five pixels of zero padding at the image boundaries and average the local scores over all pixel locations and RGB channels.

\paragraph{LPIPS.}
We use the AlexNet backbone with LPIPS v0.1 weights. At each layer, we compute the weighted squared difference between normalized features at corresponding locations and average over spatial positions. We sum the resulting scores across layers to obtain one score per test image pair.

\section{Detailed Method and Implementation}
For GAMES, we evaluate the final scene saved at the end of the workflow.

\subsection{Object-Centric Scene Graph Construction}

\subsubsection{Object-Level Evidence Aggregation}
\label{supp_sec_obj_evi_agg}

\paragraph{Cross-view voting.} Boxer fuses per-view 3D detections into object candidates, each with a 3D bounding box and a category label. In each view, Boxer uses an OWLv2\footnote{Matthias Minderer, Alexey Gritsenko, and Neil Houlsby. \textit{Scaling Open-Vocabulary Object Detection}. arXiv:2306.09683, 2023.} detection box to predict a 3D box, and SAM~3 uses the same 2D box to predict an instance mask. The shared detection links each mask to its per-view 3D box. After grouping synonymous category labels, we match each per-view box to the same-category fused candidate with the highest 3D IoU, provided that the IoU is at least 0.10.

To construct the instance point cloud $\mathcal{P}_i$ in Eq.~\eqref{eq:object_evidence}, we project nearby points estimated by Pi3X into the views in which they are visible. Each mask casts a vote for a point if the projected point lies within the mask. We weight each vote by mask quality, mask area, detection confidence, and the distance from the point to the 3D box. For each point--candidate pair, we sum the strongest vote from each view to obtain the candidate score.

A candidate qualifies for a point if it receives votes in at least three views and in at least half of the views where the projected point is visible within the detection region for that candidate. We assign the point to the highest-scoring qualifying candidate. A point remains unassigned if no candidate qualifies or if the two highest qualifying scores differ by less than 10\% of the higher score. We then use DBSCAN to remove small fragments from each instance point cloud.

\paragraph{Complementary reference views.} To construct the observation set $\mathcal{O}_i$ in Eq.~\eqref{eq:object_evidence} of the main paper, we project the instance point cloud $P_i$ into each image and use depth to determine point visibility. For each view $v$ in which the object is visible, we compute a quality score that accounts for projected size, visible point count, box centering, and image coverage:
\[
\begin{aligned}
Q_v ={}& \min\!\left(1,\frac{\sqrt{a_v}}{\tau_a}\right)
          \min\!\left(1,\frac{n_v}{\tau_n n_{\max}}\right) \\
       &\cdot \bigl[(1-\lambda_c)+\lambda_c c_v\bigr]
              \bigl[(1-\lambda_b)+\lambda_b b_v\bigr].
\end{aligned}
\]
Here $a_v$ is the area of the 2D bounding box enclosing the visible points, normalized by the image area. The number of visible points is $n_v$, and $n_{\max}$ is the maximum of this count across views of the object. The terms $c_v$ and $b_v$ measure box centering and the fraction of the projected 3D box that lies within the image, respectively. We set $\tau_a=0.35$, $\tau_n=0.60$, $\lambda_c=0.15$, and $\lambda_b=0.75$.

We start with the highest-scoring view. At each subsequent step, we form a candidate set $C$ from the remaining views whose scores are at least $\rho=0.95$ times the highest remaining score. We then select the candidate that maximizes its minimum angular separation from the views already selected. Let $J_i$ be the set of selected view indices and $\mathbf{d}_v$ the unit vector from the object center to camera $v$. We select the next view as
\[
v^\star = \arg\max_{v\in C}\min_{u\in J_i}
          \arccos\!\left(\mathbf{d}_v^\top\mathbf{d}_u\right).
\]
We stop once four views have been selected or no candidates remain.

\subsubsection{Hierarchical Relation Inference}

Room surfaces form the structural roots of the scene graph. For each object, we use geometric contact to propose a direct parent and a relation type (support or attachment) when a candidate qualifies. We then use the selected RGB views to verify these proposals and, when the visual evidence is sufficient, identify a direct parent and relation type for objects that received no geometric proposal.

\paragraph{Support.} To determine whether object $j$ supports object $i$, we project the point cloud of $i$ onto a horizontal grid and collect the lowest point in each occupied cell into $\mathcal{B}_i$. The contact set $C_{ij}$ contains points in $\mathcal{B}_i$ that lie within $6\,\mathrm{cm}$ horizontally of a sample on a near-horizontal surface of $j$ and fall between $2\,\mathrm{cm}$ below and $8\,\mathrm{cm}$ above that same sample. We define support coverage as
\[
r_{ij}=\frac{|C_{ij}|}{|\mathcal{B}_i|}.
\]
A candidate qualifies if it has at least three contact points and $r_{ij}\geq 0.25$. We rank qualifying candidates by coverage, breaking ties in favor of the smaller vertical gap.

\paragraph{Attachment.} For categories eligible for attachment, such as whiteboards, switches, mirrors, and handles, at least three sampled points must lie within $8\,\mathrm{cm}$ of the candidate wall or host object. These points must also account for at least $25\%$ of all sampled points of the target object. We prioritize attachment to a wall or another object, followed by support from another object and then support from the floor.

\paragraph{Visual verification.}\
For each object $i$, we provide the VLM with the full RGB image $I_v$ and the 2D bounding box of $i$ for each selected observation $v \in \mathcal{J}_i$ in Eq.~\eqref{eq:object_evidence}. The box marks the target in each view, while the full image provides context for identifying its direct support or attachment surface. The VLM uses this visual evidence to verify and, where necessary, revise the parent and relation type proposed by geometry. When geometry yields no proposal, it infers both from the images. Before adopting these relations, we check that the resulting graph is acyclic.

\subsection{Hybrid Scene Initialization and Alignment}

\subsubsection{Object Reference Synthesis}

For each object $i$, we crop the image region enclosing the projections of its visible 3D points in up to four complementary RGB views and arrange the crops in a $2\times2$ grid. Given the category $c_i$ and the approximate dimensions from the estimated box $B_i$, the VLM checks whether the crops reveal the overall shape, key parts, and boundaries with surrounding objects. If the evidence is insufficient, the VLM records what is missing and omits the object from the initial scene. During scene completion, the agent adds the object only if it independently rediscovers and confirms it in the original images.

The VLM conditions image generation on the verified grid to synthesize a slightly oblique front view of the entire object against a black background. The prompt instructs the model to preserve the observed silhouette, proportions, materials, colors, and the number and arrangement of parts while removing occluders and unrelated objects. We use the synthesized reference for asset initialization and the original observations for alignment and subsequent geometric refinement.

\subsubsection{Hybrid Asset Modeling}

\paragraph{Route selection.} Given the synthesized reference, object category, and approximate box dimensions, the VLM selects procedural modeling only for support, storage, or display furniture with regular geometry whose visible silhouette and main parts can be reproduced with a small set of geometric primitives. Both criteria also apply to furniture with movable parts. For objects selected for procedural modeling, the VLM specifies how to construct the parts. For example, a cabinet can be modeled with panels, drawers, and handles, with joints for the drawers. The VLM routes all remaining objects, including chairs, sofas, plants, and furniture with complex curved or ornamental surfaces, to TRELLIS.2 for image-to-3D generation.

\paragraph{Procedural asset initialization.} The modeling agent uses the reference, target dimensions, and part construction plan to write and execute a Blender script. The script fits the asset to the target width, height, and depth while preserving the proportions, number, arrangement, and materials of the visible parts. For each movable part, it specifies the type and range of motion, such as rotation about a hinge or translation along runners.

We render front and closed views, along with an open view for assets with movable parts. A VLM checks the presence, number, and placement of salient parts against the reference. Geometric checks assess connectivity and joint validity. If either check reveals missing features or major geometric failures, the modeling agent revises the script, with one corrective attempt by default. We export the initial asset as a GLB file and retain the Blender script.

\subsubsection{Orientation Alignment}

\paragraph{Multi-view rotation estimation.}
For each object, we render the asset at its initial pose from each selected viewpoint and use Orient Anything V2 to estimate the relative rotation between each rendering and its corresponding photograph. We transform each estimate into world coordinates using the corresponding camera pose and extract the angle of rotation about the vertical axis. We combine similar angles across views using a weighted circular mean and add the resulting representative angle to the candidate set for the subsequent search.

\paragraph{Candidate screening and feature ranking.}
Before rendering a candidate angle $\theta$, we check whether the rotated asset is consistent with the observed point cloud.
For each observed point, we measure the distance to the nearest sampled point on the rotated asset surface.
We compute the root-mean-square of the smallest $85\%$ of these distances.
Relative to the initial pose, the candidate must reduce this error by at least $3\,\mathrm{mm}$ and by at least $10\%$.

We render each candidate that passes the geometric check from the same set of selected viewpoints.
Using DINOv3 features, we match foreground patches in each rendering to nearby patches in the corresponding photograph and compute a per-view feature distance $D_v(\theta)$ based on cosine similarity.
We score each candidate by its weighted mean feature distance
\[
    \bar{D}(\theta)
    = \frac{\sum_v \omega_v D_v(\theta)}{\sum_v \omega_v}
\]
The weight $\omega_v$ is the view-selection score $Q_v$ (Section~\ref{supp_sec_obj_evi_agg}) divided by the number of selected views whose viewing directions lie within $15^\circ$ of that of $v$, including $v$ itself.

\paragraph{Coarse-to-fine refinement.}
We select the coarse angle $\theta_1$ with the lowest $\bar{D}$ as the first refinement center.
Among the candidates at least $45^\circ$ from $\theta_1$, we identify the angle $\theta_2$ with the lowest $\bar{D}$.
We use $\theta_2$ as a second refinement center only if $\bar{D}(\theta_2) - \bar{D}(\theta_1) \leq 0.003$.
If no candidate meets both conditions, we refine $\theta_1$ alone.

Around each selected center, we propose additional angles at $7.5^\circ$ intervals.
We apply the same point-to-surface check to each new angle.
For those that pass, we render the asset from the same viewpoints and compute the multi-view DINOv3 distance.
Let $\mathcal{C}_i$ denote all coarse and refined candidates that pass the geometric check and receive a valid feature score.
We select
\[
    \theta^\star
    = \underset{\theta \in \mathcal{C}_i}{\arg\min}\,
      \bar{D}(\theta)
\]

\paragraph{Update criterion.}
We apply the selected orientation correction $\theta^\star$ only if it reduces the weighted mean feature distance by at least $0.01$ relative to the initial pose.

\subsection{Hierarchy-Guided Agentic Refinement}

\subsubsection{Hierarchical Refinement Scheduling}

Algorithm~\ref{alg:supp_hierarchical_scheduling} first refines the room structure and fixed fixtures, then processes objects in parent-to-child order, sorting objects lexicographically by ID within each group. Each refinement task reads the current scene and the evidence for the target object, updates only the geometry and pose of that object, and saves the updated scene before the next task begins. Dependent objects are thus refined against the updated support or attachment surfaces of their parents. In the ablation study (Section~\ref{sec:ablation_studies} of the main paper), both variants update the shared scene after each object refinement. GR only follows a fixed lexicographic order by object ID, whereas GR + HG follows a parent-to-child order. Table~\ref{tab:supp_per_scene_ablation} reports the per-scene results.

\begingroup
\renewcommand{\thealgorithm}{S1}
\begin{algorithm}[t]
\caption{Hierarchical Refinement Scheduling}
\label{alg:supp_hierarchical_scheduling}
\begin{algorithmic}[1]
\Require Initial scene $S_0$, scene graph $G$, observations $O$, object evidence $\{A_i\}$
\State $S \gets \Call{RefineBackground}{S_0,G,O}$
\For{$T$ in \Call{ParentToChildLevels}{$G$}}
    \For{each $i$ in \Call{SortByID}{$T$}}
        \If{$i$ is procedural}
            \State $S \gets \Call{RefineProcedural}{S,i,A_i}$
        \Else
            \State $S \gets \Call{RefineLattice}{S,i,A_i}$
        \EndIf
    \EndFor
\EndFor
\State \Return $S$
\end{algorithmic}
\end{algorithm}
\endgroup

\paragraph{Background refinement.} The room structure provides the spatial reference for subsequent object placement. The agent compares the input photographs with renderings from the same viewpoints and uses depth measurements to refine wall junctions, floor boundaries, and ceiling height. For doors and windows, it determines the location and dimensions of each wall opening, then aligns the frame and associated components with the opening. Where the photographs provide sufficient evidence, it places fixed fixtures on their attachment surfaces. Before saving the refined background to the shared scene, the agent checks wall continuity, opening extents, and component placement using renderings and mesh inspection.

\subsubsection{Observation-Guided Geometric Refinement}

\paragraph{Procedural geometry refinement.} For each object $i$, the agent overlays rendered contours on the original photographs in $\mathcal{O}_i$. Mismatches along the silhouette and visible part boundaries guide which dimensions and positions to measure. For a planar part, the agent fits a plane $\mathbf{n}^\top\mathbf{x}+b=0$ to depth samples from the part interior and intersects it with the camera ray through each visible boundary pixel. Given the camera center $\mathbf{o}$ and ray direction $\mathbf{d}$, the intersection is
\[
\mathbf{x}=\mathbf{o}-
\frac{\mathbf{n}^\top\mathbf{o}+b}{\mathbf{n}^\top\mathbf{d}}\,\mathbf{d}.
\]
These intersections yield 3D boundary points for measuring part widths and spacings even when the recorded depth at a boundary pixel belongs to an occluder.

If a single view provides insufficient evidence, the agent takes measurements from additional views and combines the supported corrections into a single parameter update. To correct object-level discrepancies, it adjusts the center, dimensions, and orientation about the vertical axis. To correct part-level discrepancies, it edits part dimensions and relative positions in the modeling script. For movable parts, it updates the joint origins while preserving motion axes and ranges. After each update, the agent checks contour and part alignment against the original views and records any residual discrepancies. Each procedural asset undergoes up to two refinement iterations.

\paragraph{Control-lattice mesh deformation.} Before each edit, the agent examines the photographs, the instance point cloud, and a preview of the lattice with indexed control nodes. It identifies the region to correct, the observations supporting the correction, and the shape features to preserve. It treats occluded regions and gaps in the point cloud as uncertain. Based on the available evidence, the agent selects which nodes to move or hold fixed and specifies the displacements of the selected nodes relative to the initial lattice.

After each edit, the agent assesses the result using contour overlays and geometric checks. If the discrepancy persists in the same region, it adjusts the same nodes again. If the edit distorts a feature marked for preservation, it reduces the displacement or selects different nodes. Each generated mesh undergoes up to three refinement iterations. If the observations provide insufficient evidence for another edit, the agent stops early and records the residual discrepancy.

\subsubsection{Object Completion and Contact Correction}
\label{supp_sec_obj_completion}
\paragraph{View selection for object completion.} We prioritize views of support and storage furniture in $G$, focusing on tabletops, cabinet compartments, and shelves where missing objects may be located. For each candidate piece of furniture $i$, we select the top-ranked reference view in $\mathcal{O}_i$ and remove duplicates to form the initial view set $V$. To extend coverage, we sample regular grids at five heights in the room. Let $F_v$ be the set of grid points inside the viewing frustum of view $v$. At each step, we add the view that covers the largest number of grid points outside the frusta of the selected views:
\[
v^\star = \arg\max_{u\notin V}
\left|F_u\setminus\bigcup_{v\in V}F_v\right|.
\]
We recompute the coverage gain for the remaining views after each addition. By default, we add at most three views, stopping early if no remaining view increases coverage.

\paragraph{Recovering missing instances.} The agent compares photographs with corresponding scene renderings to inspect furniture surfaces and open storage compartments. Across the selected views, it also examines the floor and the space beneath furniture. For each suspected omission, it checks the scene inventory to determine whether the mismatch arises from a missing instance or from incorrect geometry or placement of an existing asset. Once it confirms an omission, the agent records the frame and image region that show the object, identifies the support or attachment surface, and uses calibrated depth to estimate the size and placement of the missing object. It reconstructs the object as an independent procedural asset, places it at the observed surface, and records the corresponding support or attachment relation. If the supporting surface is movable, the agent also records the corresponding part. It adds the recovered assets in batches and checks their silhouettes, scale, placement, support contacts, and intersections with neighboring objects. Algorithm~\ref{alg:supp_object_completion} summarizes the procedure, and Table~\ref{tab:supp_object_completion} reports the results.

\begingroup
\renewcommand{\thealgorithm}{S2}
\begin{algorithm}[t]
\caption{Object Completion}
\label{alg:supp_object_completion}
\begin{algorithmic}[1]
\Require Scene $S$, scene graph $G$, RGB and Pi3X depth observations $O$, extra-view budget $K$
\State $V \gets \Call{SelectFurnitureSeedViews}{G}$
\State $k \gets 0$
\While{$k<K$ and some $u\in O\setminus V$ has $\Delta(u\mid V)>0$}
    \State $v \gets \arg\max_{u\in O\setminus V}\Delta(u\mid V)$
    \State $V \gets V\cup\{v\}, \quad k\gets k+1$
\EndWhile
\State $C \gets \Call{ComparePhotosAndRenders}{S,V}$
\State $A \gets \Call{CheckInventoryAndEvidence}{C,S,O}$
\For{each $a\in A$}
    \State $h_a,\theta_a \gets \Call{MeasureSupportAndExtent}{a,O}$
    \State $\Call{AddProceduralAsset}{S,a,h_a,\theta_a}$
\EndFor
\State $\Call{InspectAndRefineBatch}{S,A,V}$
\State \Return $S$
\end{algorithmic}
\end{algorithm}
\endgroup

\paragraph{Contact correction.} After geometric refinement, we inspect the static meshes in their closed configurations for contact gaps and interpenetration along support and attachment relations. We first align objects vertically with the support surfaces of their parents while keeping horizontal positions fixed. We then propose horizontal translations to resolve remaining overlaps. Objects at the same depth in the hierarchy may move together. For overlaps between a parent and a child, we preferentially move the child. Each translation propagates through the subtree rooted at the translated object. Let $\delta_i$ denote the translation proposed for object $i$ and $\Delta_{\mathrm{parent}(i)}$ the total translation of its parent in the current round. The resulting translation for object $i$ is
\[
\Delta_i = \Delta_{\mathrm{parent}(i)} + \delta_i.
\]
After propagation, we measure the Euclidean displacement of each object from its position before contact correction, including inherited motion. If this displacement exceeds $5\,\mathrm{cm}$, we restore the original positions of the object and all objects whose motion is coupled to it by parent--child dependencies. Algorithm~\ref{alg:supp_contact_correction} summarizes the procedure.

\begingroup
\renewcommand{\thealgorithm}{S3}
\begin{algorithm}[t]
\caption{Contact Correction}
\label{alg:supp_contact_correction}
\begin{algorithmic}[1]
\Require Scene $S_0$, scene graph $G$, displacement limit $\varepsilon$
\State $S \gets \Call{AlignSupportHeights}{S_0,G,\varepsilon}$
\While{collisions remain and the budget permits}
    \State $\delta \gets \Call{ProposeHorizontalShifts}{S,G}$
    \For{each object $i$ in parent-to-child order}
        \State $\Delta_i \gets \Delta_{\mathrm{parent}(i)}+\delta_i$
    \EndFor
    \State $S \gets \Call{ApplyBoundedShifts}{S,\Delta,S_0,\varepsilon}$
\EndWhile
\State \Return $S$
\end{algorithmic}
\end{algorithm}
\endgroup

\subsubsection{Material and Lighting Refinement}

We keep geometry and object poses fixed throughout appearance refinement and alternate between material and lighting updates. With lighting fixed, the agent compares whole-room renderings with the corresponding photographs and uses base-color, roughness, and metallic passes to identify textures, colors, and reflectance parameters that need adjustment. With materials fixed, it calibrates global illumination by comparing brightness patterns, color casts, and shadows across views.

We initialize lighting from visible windows and light fixtures, refine the wall, floor, and ceiling materials, and then calibrate global illumination. Under the calibrated lighting, the agent refines object materials in parent-to-child batches, evaluating each batch in whole-room renderings that capture occlusions, reflections, and shadows from surrounding objects. After this initial pass, each round updates global lighting and then refines all scene materials with the updated lighting held fixed. GAMES runs up to five such rounds, with $K$ denoting the round budget in Algorithm~\ref{alg:supp_material_lighting}.

\begingroup
\renewcommand{\thealgorithm}{S4}
\begin{algorithm}[t]
\caption{Material and Lighting Refinement}
\label{alg:supp_material_lighting}
\begin{algorithmic}[1]
\Require Scene $S$, scene graph $G$, photographs $O$, round budget $K$
\State \Call{InitializeLighting}{$S,O$}
\State \Call{RefineMaterials}{$S,\mathrm{room},O$}
\State \Call{CalibrateLighting}{$S,O$}
\For{$B$ in \Call{ParentFirstBatches}{$G$}}
    \State \Call{RefineMaterials}{$S,B,O$}
\EndFor
\For{$k=1,\ldots,K$}
    \State \Call{CalibrateLighting}{$S,O$}
    \State \Call{RefineMaterials}{$S,\mathrm{all},O$}
\EndFor
\State \Return $S$
\end{algorithmic}
\end{algorithm}
\endgroup

\begin{table*}[t]
    \centering
    \caption{\textbf{Per-scene geometric ablation on ScanNet++.} All four variants share the same initialization. GR denotes observation-guided geometric refinement, HG hierarchical guidance, and OC object completion. The mean rows retain the precision reported in the main paper.}
    \label{tab:supp_per_scene_ablation}
    \small
    \begin{tabular*}{\textwidth}{@{\extracolsep{\fill}}lcccc@{}}
        \toprule
        \textbf{Scene} & \textbf{Init} & \textbf{GR only} & \textbf{GR + HG} & \textbf{GR + HG + OC} \\
        \midrule
        \multicolumn{5}{@{}l}{\textbf{Chamfer distance (cm, lower is better)}} \\
        8b5caf3398 & 13.959 & 5.127 & 3.708 & 3.685 \\
        f34d532901 & 15.845 & 4.976 & 4.879 & 4.801 \\
        1c7a683c92 & 21.026 & 5.205 & 4.990 & 4.773 \\
        303745abc7 & 12.327 & 5.419 & 5.006 & 4.998 \\
        56a0ec536c & 10.397 & 5.376 & 5.234 & 4.952 \\
        \textbf{Mean} & \textbf{14.7107} & \textbf{5.2207} & \textbf{4.7633} & \textbf{4.6417} \\
        \midrule
        \multicolumn{5}{@{}l}{\textbf{F@5cm (\%, higher is better)}} \\
        8b5caf3398 & 50.488 & 60.012 & 80.449 & 80.636 \\
        f34d532901 & 43.697 & 64.750 & 68.411 & 68.933 \\
        1c7a683c92 & 22.644 & 71.210 & 73.288 & 74.272 \\
        303745abc7 & 37.443 & 67.981 & 71.530 & 71.575 \\
        56a0ec536c & 47.636 & 71.425 & 72.754 & 73.776 \\
        \textbf{Mean} & \textbf{40.3815} & \textbf{67.0757} & \textbf{73.2863} & \textbf{73.8383} \\
        \midrule
        \multicolumn{5}{@{}l}{\textbf{Normal consistency (\%, higher is better)}} \\
        8b5caf3398 & 73.108 & 82.982 & 83.955 & 83.922 \\
        f34d532901 & 67.564 & 78.516 & 79.276 & 79.550 \\
        1c7a683c92 & 63.727 & 83.139 & 83.659 & 83.891 \\
        303745abc7 & 70.798 & 83.962 & 83.901 & 83.871 \\
        56a0ec536c & 70.439 & 77.373 & 77.705 & 78.048 \\
        \textbf{Mean} & \textbf{69.1273} & \textbf{81.1945} & \textbf{81.6991} & \textbf{81.8563} \\
        \bottomrule
    \end{tabular*}
\end{table*}

\section{Limitations}

\subsection{Failure Cases}

Limited view coverage can leave too little evidence to determine the shape of the target object. In such cases, the synthesized reference may misrepresent the observed shape, and the initialized asset may deviate too far for subsequent refinement to recover it. Errors in instance segmentation or estimated 3D boxes can also propagate to downstream reconstruction. For objects with complex geometry, such as chairs, individual legs may remain incorrectly oriented after refinement.

\subsection{Scope and Future Work}

\paragraph{Scene scope.} GAMES reconstructs one room at a time, using floors, walls, and ceilings to organize support and attachment relations. The current graph represents spatial dependencies within a single room. Extending it to multiple rooms could connect room-level graphs through doorways and represent a door and its frame observed from either side as shared components. For outdoor scenes, terrain and building facades could serve as graph nodes, with local surface geometry and orientation providing evidence for support and attachment on uneven terrain and along facades.

\paragraph{Object modeling granularity.} GAMES selects a single modeling route per object. For objects that combine curved surfaces with movable parts, procedural modeling can struggle to reproduce irregular geometry, while control-lattice deformation alone cannot directly represent relative motion between parts. Selecting the modeling route at the part level could combine generated meshes for complex surfaces with explicit joints for movable parts, allowing joint locations and motion axes to be calibrated during shape refinement.

\paragraph{Motion clearance.} For assets with movable parts, we construct joints and opening mechanisms from structures visible in the reference images and check joint validity and potential interference between parts. Scene-level correction addresses support gaps and static interpenetration in the closed configuration. This correction prioritizes fidelity to the observed layout, so clearance throughout the full opening motion is beyond its scope.

\section{Per-Scene Geometric Ablation}

Table~\ref{tab:supp_per_scene_ablation} reports per-scene results for the five ScanNet++ scenes used in Table~\ref{tab:ablation} of the main paper.

With the same initialization, editing tools, and iteration limits, GR + HG reduces CD and increases F@5cm in all five scenes relative to GR only. The F@5cm gains range from 1.329 to 20.437 percentage points, with a median of 3.549 and the largest gain in \texttt{8b5caf3398}. Normal consistency improves in four scenes and decreases by 0.061 percentage points in \texttt{303745abc7}. These results support the benefit of parent-to-child scheduling for geometric refinement when both variants update the shared scene after each object refinement.

\section{Object Completion Evaluation}

We evaluate object completion on the same five ScanNet++ scenes using the official instance segmentation annotations. We exclude walls, floors, ceilings, and annotation editing markers (\texttt{REMOVE}/\texttt{SPLIT}). The retained instances include furniture, doors, windows, and lights.

We establish correspondences by comparing the official labels, scan geometry, and RGB photographs with the reconstructed assets and their parts. Each represented ground-truth instance counts once, regardless of errors in position, orientation, or shape. A compound asset can account for multiple ground-truth instances when the corresponding components are present. A single proxy for multiple objects counts as one instance. Coverage is the fraction of retained ground-truth instances represented in the reconstructed scene.

Across 356 ground-truth instances, object completion recovers 61 missing instances. Mean coverage increases from 74.0\% to 91.1\% when each scene is weighted equally (Table~\ref{tab:supp_object_completion}).

\begin{table}[t]
    \centering
    \caption{\textbf{Gains from object completion.} Before and after correspond to GR + HG and GR + HG + OC, respectively. Gain is the number of recovered instances. The mean row weights each scene equally.}
    \label{tab:supp_object_completion}
    \small
    \setlength{\tabcolsep}{2pt}
    \begin{tabular*}{\columnwidth}{@{\extracolsep{\fill}}lcccc@{}}
        \toprule
        \textbf{Scene} & \textbf{GT} & \textbf{Before} & \textbf{Gain} &
        \shortstack{\textbf{Coverage}\\\textbf{(\%)}} \\
        \midrule
        8b5caf3398 & 50  & 36 & +9  & 72.0 / 90.0 \\
        f34d532901 & 82  & 54 & +20 & 65.9 / 90.2 \\
        1c7a683c92 & 85  & 62 & +16 & 72.9 / 91.8 \\
        303745abc7 & 31  & 25 & +4  & 80.6 / 93.5 \\
        56a0ec536c & 108 & 85 & +12 & 78.7 / 89.8 \\
        \midrule
        \textbf{Mean} & \textbf{--} & \textbf{--} & \textbf{--} & \textbf{74.0 / 91.1} \\
        \bottomrule
    \end{tabular*}
\end{table}

\section{Additional Qualitative Results}

\begin{figure*}[t]
    \centering
    \includegraphics[width=\textwidth]{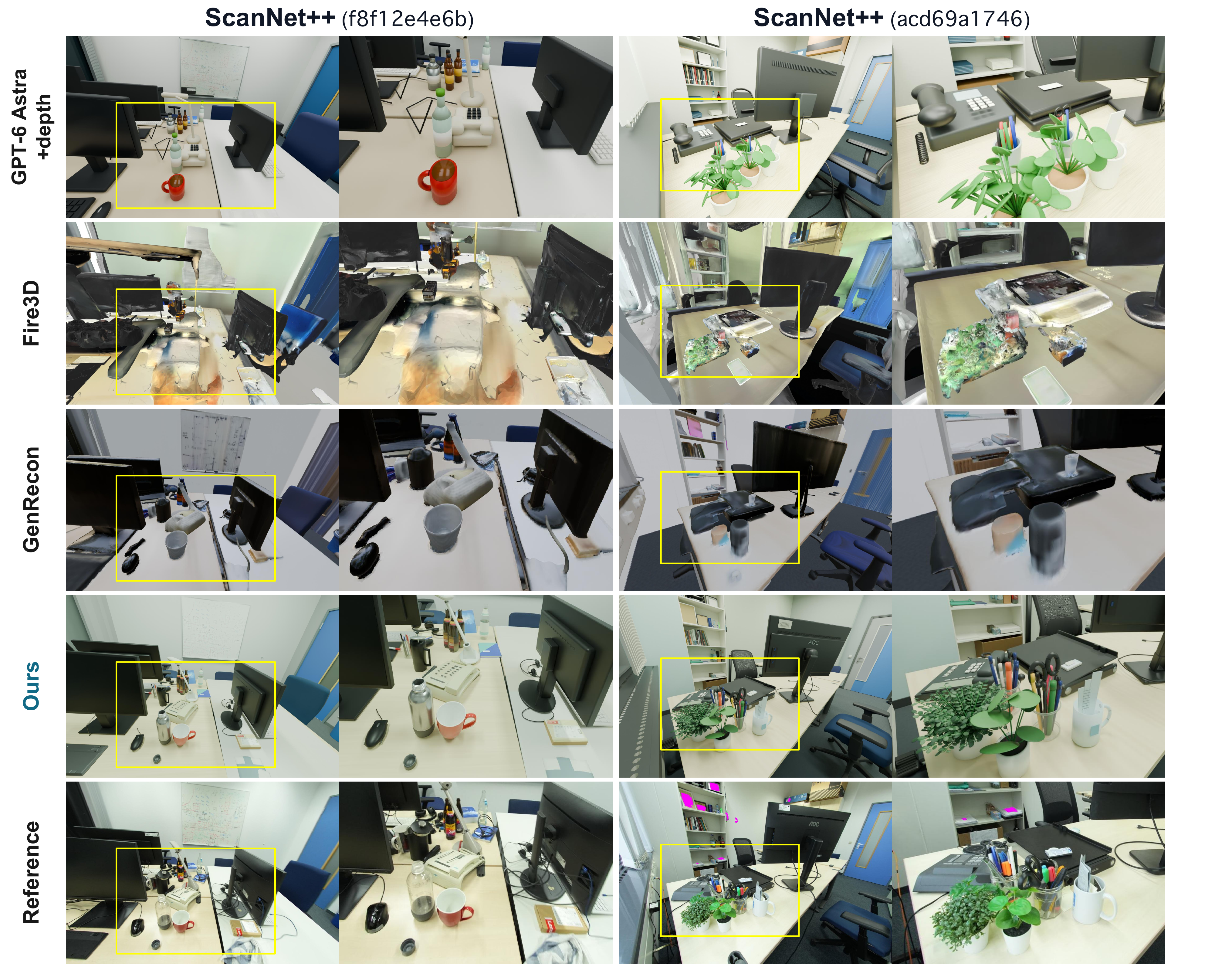}
    \caption{\textbf{Qualitative comparison on two ScanNet++ scenes.} The left and right panel pairs show \texttt{f8f12e4e6b} and \texttt{acd69a1746}, respectively. Within each pair, yellow boxes mark the regions enlarged in the adjacent panels. From top to bottom, the rows show GPT-6 Astra+depth, Fire3D, GenRecon, GAMES (ours), and the reference photograph. The close-ups highlight how GAMES recovers small tabletop objects and their relative placement, including the bottle, mug, and telephone in the left scene and the plants and pen holders in the right scene.}
    \label{fig:supp_qualitative_1}
\end{figure*}

\begin{figure*}[t]
    \centering
    \includegraphics[width=\textwidth]{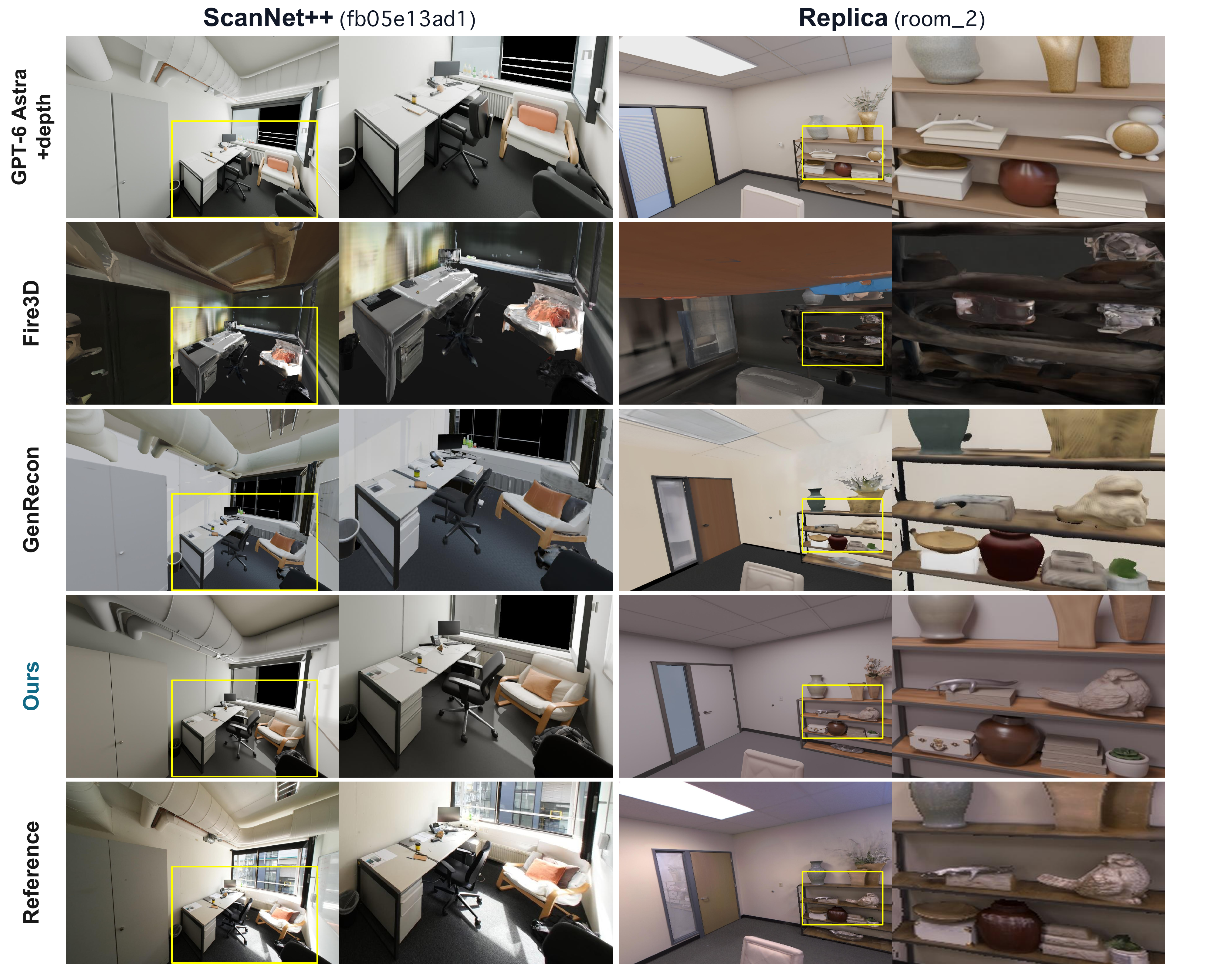}
    \caption{\textbf{Qualitative comparison on ScanNet++ and Replica.} The left and right panel pairs show \texttt{fb05e13ad1} from ScanNet++ and \texttt{room\_2} from Replica, respectively. Yellow boxes mark the regions enlarged in the adjacent panels. From top to bottom, the rows show GPT-6 Astra+depth, Fire3D, GenRecon, GAMES (ours), and the reference image. The close-ups highlight the desk and seating arrangement in ScanNet++ and the shapes and placement of small objects across the shelves in Replica.}
    \label{fig:supp_qualitative_2}
\end{figure*}

\begin{figure*}[t]
    \centering
    \includegraphics[width=\textwidth]{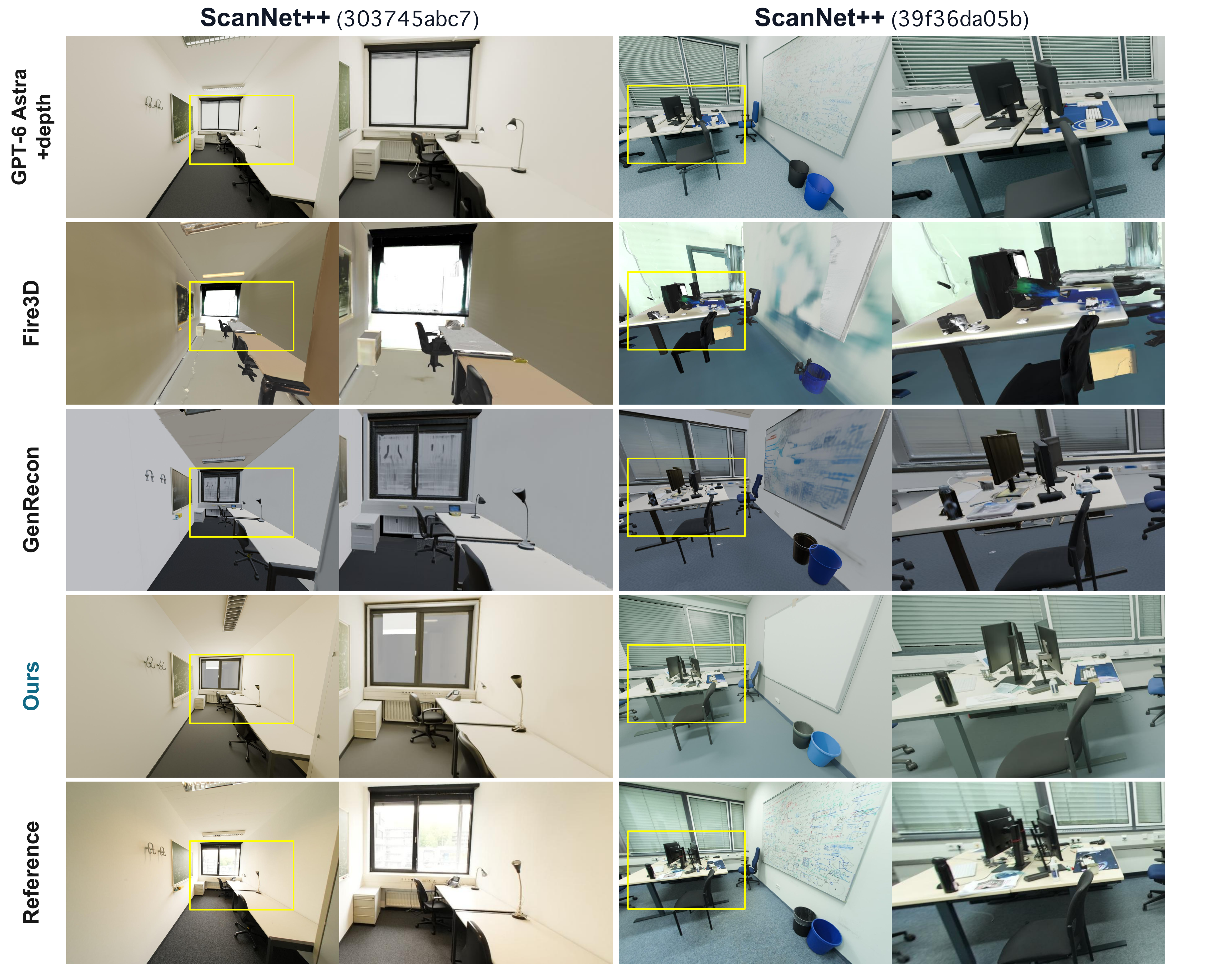}
    \caption{\textbf{Qualitative comparison on two ScanNet++ scenes.} The left and right panel pairs show scenes \texttt{303745abc7} and \texttt{39f36da05b}, respectively. Yellow boxes mark the regions enlarged in the adjacent panels. From top to bottom, the rows show GPT-6 Astra+depth, Fire3D, GenRecon, GAMES (ours), and the reference photograph. The close-ups show the alignment of the window frame and the placement of the desk and chairs in the left scene, and the relative placement of the monitors and small desktop objects in the right scene.}
    \label{fig:supp_qualitative_3}
\end{figure*}

\begin{figure*}[t]
    \centering
    \includegraphics[width=\textwidth]{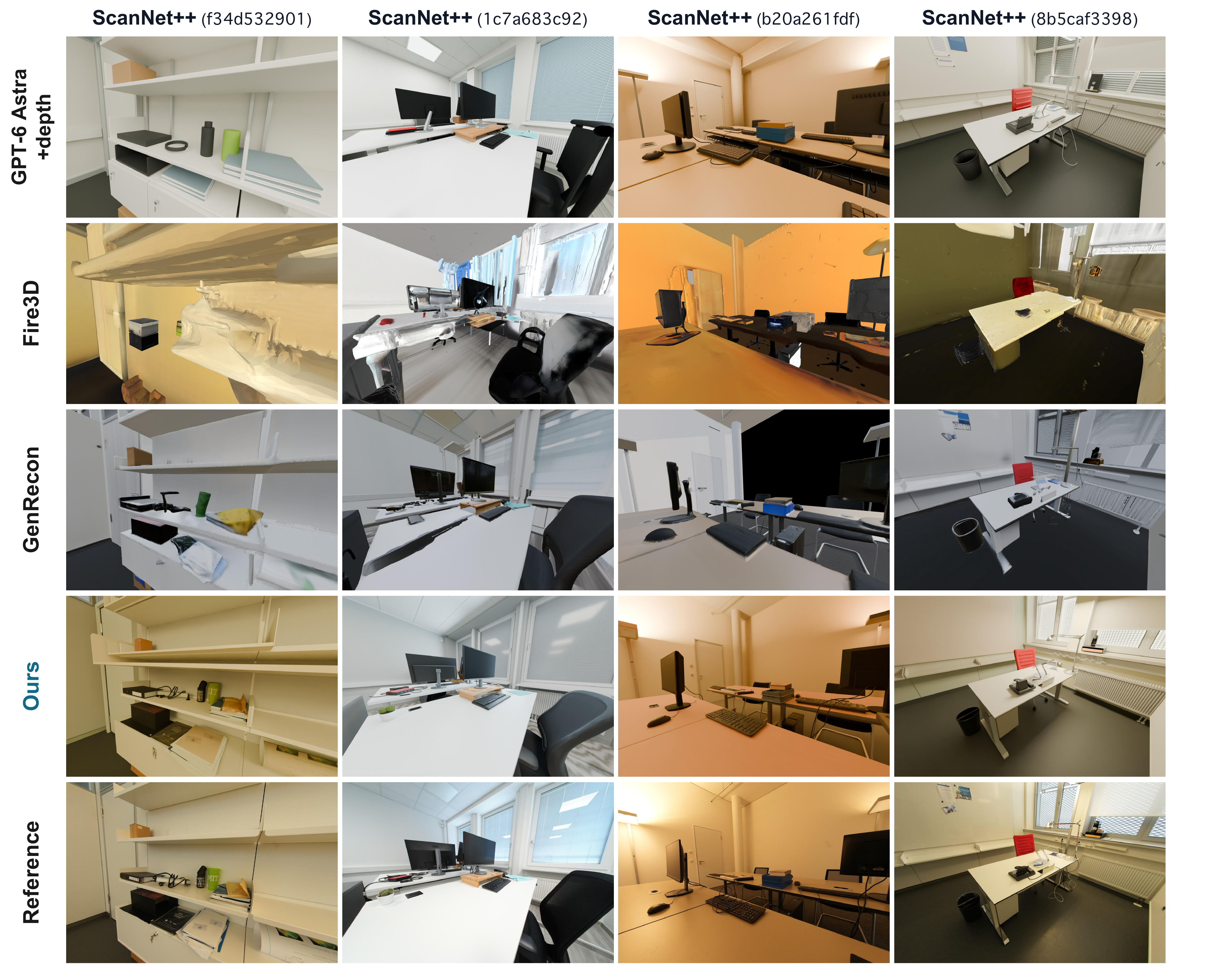}
    \caption{\textbf{Qualitative comparison on four ScanNet++ scenes.} From left to right, the columns show scenes \texttt{f34d532901}, \texttt{1c7a683c92}, \texttt{b20a261fdf}, and \texttt{8b5caf3398}. From top to bottom, the rows show GPT-6 Astra+depth, Fire3D, GenRecon, GAMES (ours), and the reference photograph. The comparisons highlight the reconstruction of small objects on shelves and desks, the placement of monitors and seating, and the differences in room illumination across scenes.}
    \label{fig:supp_qualitative_4}
\end{figure*}

Figures~\ref{fig:supp_qualitative_1}--\ref{fig:supp_qualitative_4} present additional qualitative comparisons on ten scenes from ScanNet++ and Replica listed in Table~\ref{tab:dataset}. Figures~\ref{fig:supp_qualitative_1}--\ref{fig:supp_qualitative_3} pair each scene view with a magnified crop.

\clearpage

\clearpage

\clearpage

\end{document}